\documentclass[11pt]{article}
\usepackage[margin=1in]{geometry}
\usepackage{amsmath,amssymb}
\usepackage{graphicx}
\usepackage{booktabs}
\usepackage{multirow}
\usepackage{array}
\usepackage{longtable}
\usepackage{pdflscape}
\usepackage[table]{xcolor}
\usepackage{subcaption}
\usepackage{hyperref}
\usepackage{url}

\title{A Novel Node-based Modulo-K Clustering Tree\\ for Automatic Traffic Incident Classification\thanks{This manuscript was drafted on 3 August 2017.}}
\author{Carol H.\,M. Wong \\ \small 12207756@life.hkbu.edu.hk \and Henry Y.\,T. Ngan, Senior Member, IEEE\thanks{Corresponding author: ngan.henry@gmail.com} \\ \small Director, Wisepine Forest, Hong Kong \\ \small ngan.henry@gmail.com \and Nelson H.\,C. Yung, Senior Member, IEEE \\ \small Principal Expert, Yung \& Partners Limited \\ \small ypl.nyung@gmail.com \and Alan Wee-Chung Liew, Senior Member, IEEE \\ \small School of Information \& Communication Technology, Griffith University, Australia \\ \small a.liew@griffith.edu.au}
\date{}

\begin{document}
\maketitle

\begin{abstract}
Outlier detection (OD) is popular in data science. Data collection is daily non-stop collected in various domain like business transactions, online social media and transportation. It is essential and important to detect outliers such as abnormal situations and data errors in traffic data in order to deal with abnormal traffic situation for the development in road network management. In this paper, a novel node-based modulo-$k$ (MK) clustering tree OD method is proposed for a real large-scale traffic database from a 4-arm junction at Hong Kong. Traffic data in the traffic database was proceeded a transformation from a video format to a spatial-temporal (ST) signal format. The ST-signal is projected as two-dimensional (2D) or three-dimensional (3D) datapoints by a principal component analysis (PCA). This proposed MK method is a hybrid method of three classical clustering-based, density-based and distance-based approaches. It contains advantages in three classical approaches and outperforms all of them in OD. It is a binary tree structure that all left nodes contain inliers only and there is a right node only extension, in which the elements in the last right node are regarded as potential outliers. With the elements at the bottommost right node, an identification of a real outlier is based on a valuable outlier score composed by Euclidean distance and local outlier. Since outliers are spatially overlapped with inliers in the dataset, a modified MK method is proposed to remedy the problem. Afterward, an Automatic Incident Classification (AIC) aims to determine three categories of outliers. Herein, the modified MK method is firstly applied to classify inliers and outliers, with a special design of a statistical inlier-and-outlier ratio to classify the two categories of outliers. An overall DSRs in the 2D and 3D extended traffic datasets for OD are 95.30\% and 96.80\%. In AIC, the classification rates of the modified MK method are 94.29\% and 96.25\% for 2D and 3D datasets, respectively.
\end{abstract}


\section{Introduction}

OD \cite{chandola2007} have been studied extensively in many different data analysis
tasks. Outliers are generally assumed to be rare and possess different
characteristics from normal instances, which are usually denoted as
inliers. Effective and efficient OD is needed in order to maintain a
high standard of data quality. OD actually provides a valuable
contribution in many practical domains, such as criminal activity
detection in cyber-security \cite{chandola2007}, network intrusion detection
\cite{chandola2007}, data cleansing in scientific research before analytics \cite{bakar2006},
defect detection in textile manufacturing \cite{ngan2011fabric,ngan2015bollinger}, and error analysis
in dental imaging calibration and registration \cite{lam2015calibration}.

In modern cities, traffic control and surveillance system (TCSS) from
the transport department (TD) invested huge effort to collect, monitor
and control \cite{chen2012intraday} traffic data from loop detector, digital video
camera, laser sensor, global positioning system (GPS), etc. For drivers,
they consider safety overtaking \cite{ngai2011overtaking}, intelligent navigation \cite{yung1997navigator},
alternative route planning, etc. Most of these research is related to
traffic flow analysis \cite{thomas2009incidents,park2003empirical}. When abnormal, sudden and unexpected
event such as traffic jams, accidents or low traffic flows happens, they
will be revealed in the traffic flow statistics. Apart from the normal
traffic situation (i.e. inliers), these other situations can be
generally regarded as abnormal situation (i.e. outliers).

When an outlier is detected, the TD can address the problem and offer
instant responses such as advising drivers to take alternative routes to
avoid causing more serious congestions, or allowing road users to access
real time road information to use the nearest public transport.
Recently, researchers have attempted to classify outliers \cite{wang2015absvm} from
traffic data into different categories. The outlier classification
further enhances the resilient capability of the TD. For example, the
classification of an outlier as a data error, a congestion or a car
accident enables appropriate responses to be taken to minimize the
recovery of the normal traffic situation. This research is motivated by
the need to develop an effective and efficient AIC method for
large-scale traffic data. This output of this research can contribute to
traffic data imputation \cite{deb2016imputation,deb2015incorrect}.

The node-based MK clustering tree proposed in this work, performed as a
semi-supervised OD method, is an integration of three classical OD
approaches: clustering-based, distance-based and density-based ones. It
is designed as a binary tree structure with $k$ clusters by
$k$-centroids. This binary tree is a one-side binary tree that is
split at its right node for the next bottom left and right nodes. At
each splitting point, the points inside the external right node are
regarded as potential outliers. At the bottom-most right node, an
outlier score based on the product of Euclidean distance and local
outlier factor (LOF) is calculated for every potential outlier. Finally,
a threshold is used to detect the outlier in the set of potential
outliers.

Most previous OD methods focused on the one-class problem to detect the
existence of an inlier or an outlier. There is little work for a
multi-class outlier classification (OC) \cite{aggarwal2015classification,fawzy2013outliers}, especially for
transportation. OC is not a trivial task because different classes of
outliers can have very similar characteristics and even located in the
same group (or cluster). In order to strengthen the capability to
differentiate outlier type, a modified MK method has been constructed,
in which a supplementary step is added to the original MK method to
detect any hidden outliers in the inlier group of the original left
nodes. The modified MK method is especially designed for an extended
version of the evaluated traffic dataset. It improves the identification
of hidden outliers located inside the inlier group (or region/cluster)
in the spatial domain. The modified MK method is found to be effective
in classifying data points into two categories: inliers and outliers.
Based on the labelling of the two categories in OD, a novel ratio based
AIC is proposed to classify the category of outliers in the final
evaluation.

This paper presents the newly designed MK method to detect outliers for
spatial databases. The first database for evaluation is from a traffic
video database \cite{thomas2009incidents} collected at a four-arm junction in Hong Kong
(Fig.~1 (a)). For 31 days, video recording has been taken with 2 sessions
per day: A.M. (07:00-10:00) and P.M. (17:00-20:00), which are assumed to
be the time of the day with the highest vehicle flows. The database was
converted to traffic flow statistics for a total of 62 sessions with
764, 027 vehicles consisting of 312,333 and 451,694 vehicles from the
A.M. and P.M. sessions, respectively, passing through the junction.

Within one cycle decided by the traffic lights, there are 19 traffic
directions \cite{ngan2015dpmm,ma2016density}. They can be classified as four Entry labeled as
`z1, z2, z3, z4' , four Exit labeled as `z5, z6, z7, z8' and eleven
entry direction distributions (EDD) labeled as `z9, z10, z11,
z12,\ldots, z18, z19'. Fig.~1(b) shows the route map of the four-arm
junction. The EDD can be East (E), South (S), West (W) and North (N)
followed with turn-left (l), turn-right (r) and straight forward (s).
For example, EDD El means a vehicle coming from the East arm heading to
the junction and then turning left to the South direction. In the 4-arm
junction, a total of 19 spatial-temporal (ST) signals was observed.

\begin{figure}[htbp]
\centering
\begin{subfigure}[b]{0.48\textwidth}
\centering
\includegraphics[width=\textwidth]{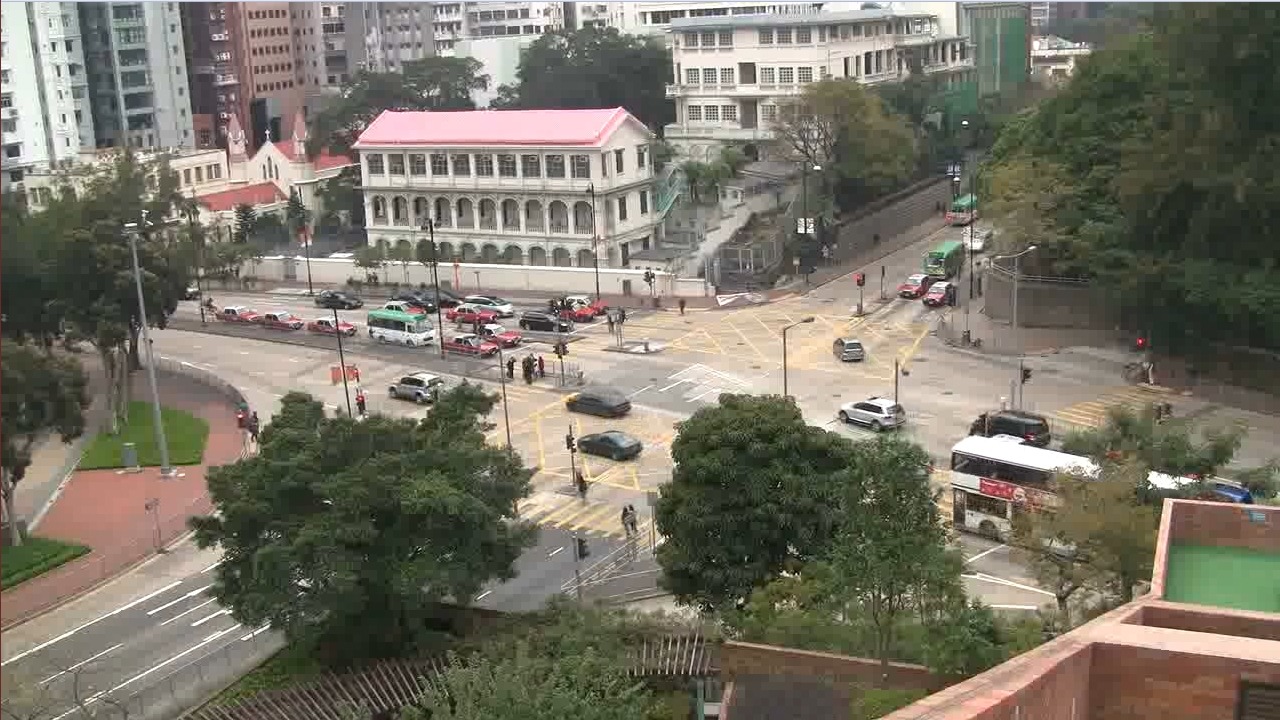}
\caption{Idea map of the 4-arm junction}
\end{subfigure}
\hfill
\begin{subfigure}[b]{0.48\textwidth}
\centering
\includegraphics[width=\textwidth]{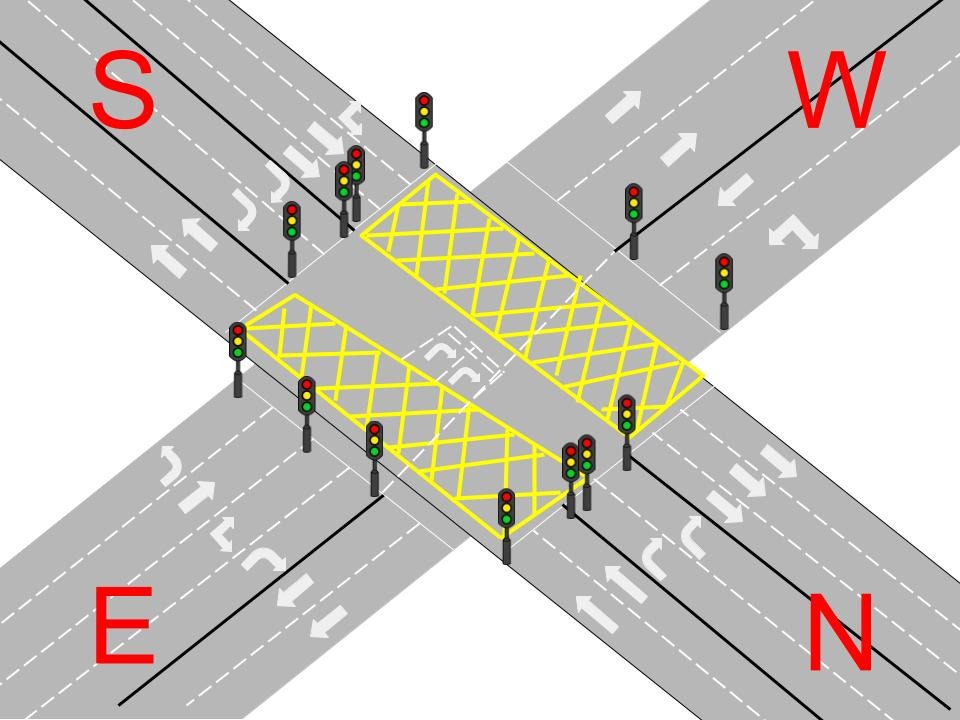}
\caption{Sample of the real scene}
\end{subfigure}
\hfill
\begin{subfigure}[b]{0.48\textwidth}
\centering
\includegraphics[width=\textwidth]{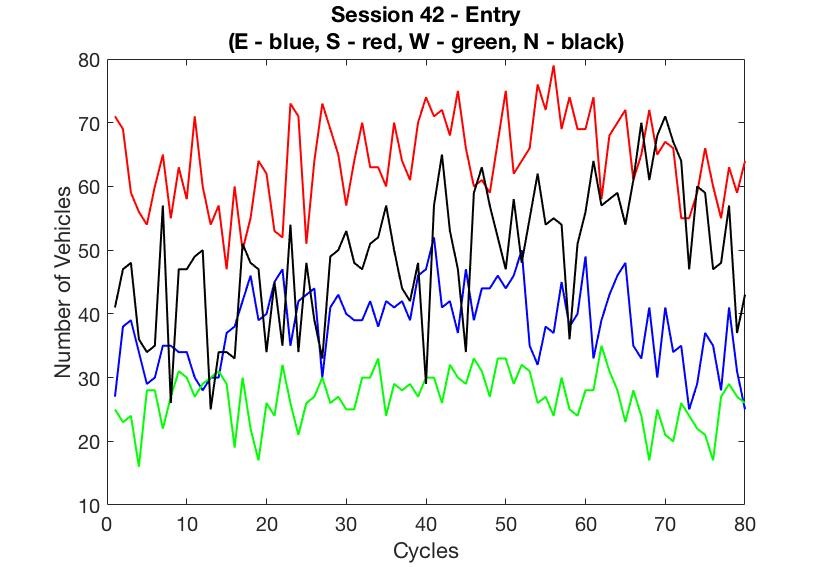}
\caption{Normal ST signals}
\end{subfigure}
\hfill
\begin{subfigure}[b]{0.48\textwidth}
\centering
\includegraphics[width=\textwidth]{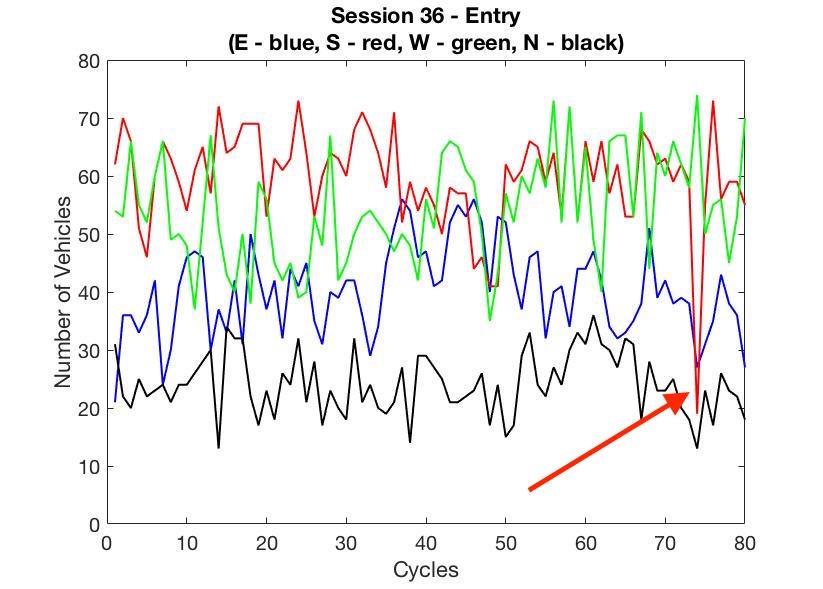}
\caption{Abnormal ST signals}
\end{subfigure}
\caption{(a) Idea map of the 4-arm junction; (b) sample of the read scene; (c) normal ST signals; (d) abnormal ST signals.}
\label{fig:fig1}
\end{figure}

Four typical normal Entry signals of Session 42 are displayed in Fig.~1(c). Another four Entry signals of Sessions 36 are shown in Fig.~1(d),
in which Entry S is abnormal. The normal and abnormal ST signals are
similar and have complicated pattern. It is difficult to differentiate
the difference between normal and abnormal ST traffic signals. Also, the
dimension of the ST traffic signal is relatively high (i.e. 80 cycles).
PCA is used to transform the ST signal into 2D and 3D datasets by
extracting the first two and first three principle coefficients,
respectively. This has been found to improve OD while reducing the
dimension effectively.

\subsection{Extended large-scale traffic dataset}

Each class of data is assumed to be independent and identically
distributed (iid) \cite{aggarwal2015classification}. Outlier in different categories is also
assumed to be iid. As they have different characteristics, outliers in
each category are grouped as a cluster. Since the original dataset only
have limited 23 samples in one direction, it is a need for an evaluation
on a larger sample set. To conduct research on high-dimensional and
multi-class outliers, a large scale simulated traffic dataset \cite{wang2015absvm}
is generated to evaluate the AIC performance. In order to simulate the
dataset closer to real situation, an additive model of embedding
Gaussian noise under a constraint of a high signal-noise-ratio (SNR) is
generated in extending the original dataset.

The simulated data is then classified into three categories by human
visual observation. Totally, there are three categories (Category is
denoted as Cat. thereafter) of data: inliers (Cat. 1), Type-I outlier
(Cat. 2) and Type-II outlier (Cat. 3). The detailed definitions and
characteristics are given in the Table~1. This more detailed information
of each category can provide useful information for traffic management
and optimize the fluency for the traffic road network. In the
large-scale simulated traffic data, the data size is 15 times of the
original dataset. Both AM sessions and PM sessions contain 345 data
points in each of the 19 ST-signals. Corresponding 2D and 3D datasets
(Stage 0 in Fig.~2) are used for evaluation. The overall flowchart of
the node-based MK AIC method is presented in Fig.~2.

\begin{table}[htbp]
\centering
\caption{Three categories of inliers and outliers.}
\label{tab:cat}
\begin{tabular}{clp{0.62\textwidth}}
\toprule
Category & Content & Definitions \\
\midrule
1 & Inlier & 1.\quad Normal traffic flow: vehicles pass though the road without smoothly without obstruction \\
2 & Type-I outlier & 1.\quad Slight jam: vehicles pass though the road slowly, or sudden delay in traffic flow \newline 2.\quad Hardware errors and transmission noise \\
3 & Type-II outlier & 1.\quad Serious traffic jams: Vehicles pass though the road slowly, or low traffic flow \\
\bottomrule
\end{tabular}
\end{table}

\begin{figure}[htbp]
\centering
\includegraphics[width=0.95\textwidth]{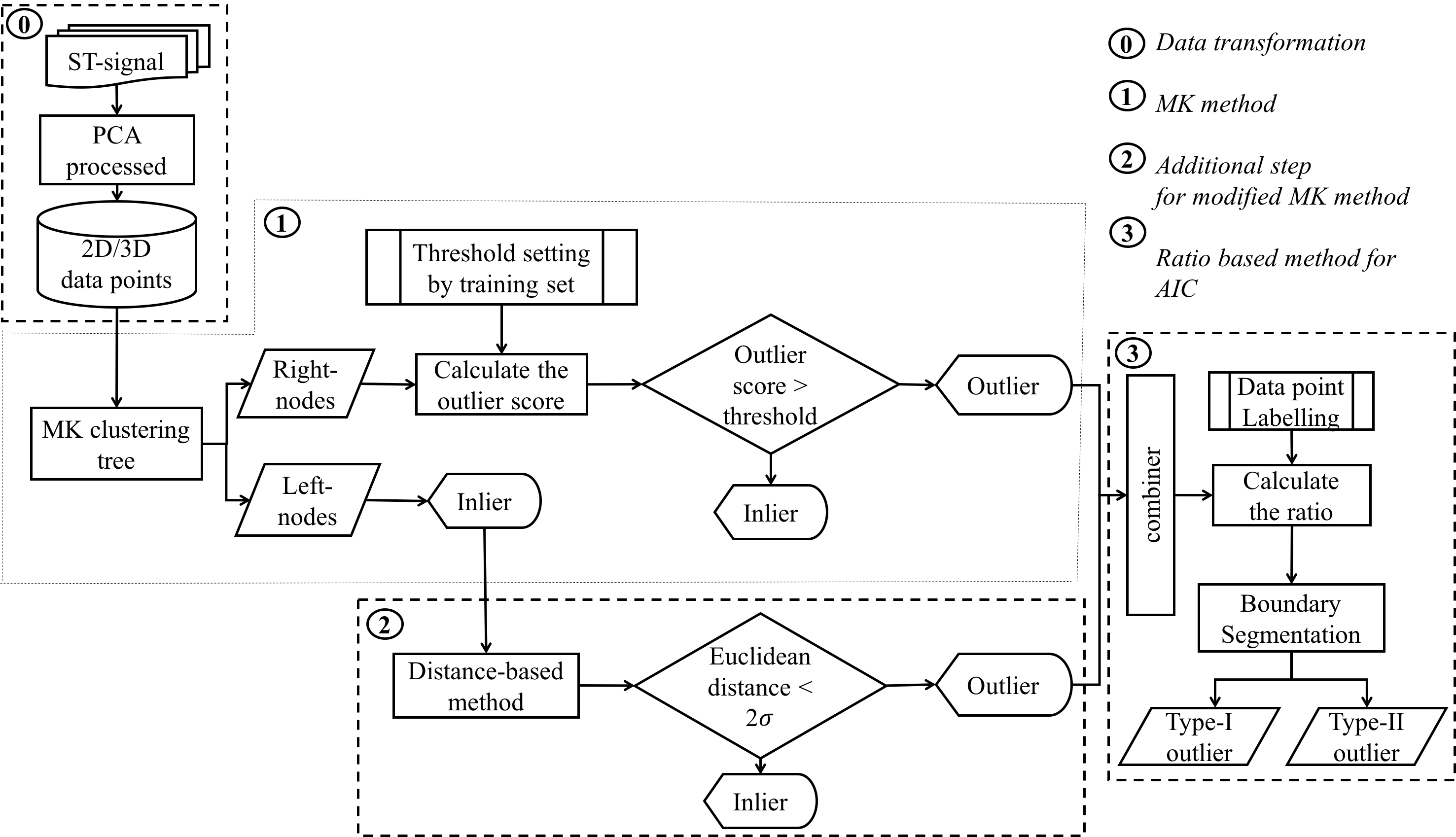}
\caption{The overall flowchart of the node-based modulo-k clustering tree AIC method.}
\label{fig:fig2}
\end{figure}

The paper has several contributions as follows:

\begin{enumerate}

\item This paper extensively extended our preliminary novel node-based MK clustering OD \cite{wong2016modulok}. This node-based MK method is to integrate popular approaches of clustering-based density-based and distance-based OD methods. The basic assumption of the MK method is that inliers clustered in one or more clusters with predefined centroids and outliers possess deviated features from inliers. The MK method has been proved to alleviate the shortcomings of three traditional approaches.

\item A modified MK OD method is proposed in a semi-supervised approach to deal with larger data size and high dimensional data. Herein, an additional step for OD is added in the detected inliers by a distance-based method. The modified MK method for large-scale simulated traffic data achieved an average of 95.30\% DSR in 2D and 96.80\% in 3D data in OD, which is comparable to the other state-of-the-art methods \cite{ngan2015dpmm,ma2016density,dang2015distance,ngan2015comparative,lam2017naive}. The modified MK method can detect hidden outlier which located inside the inlier region and classify the category of outlier.

\item The outlier classification work for traffic data in this research is relatively new in literature. A data-driven ratio-based AIC is consequently offered based on the spatial relationship among three categories : inliers, Type-I and Type-II outliers. The ratio based AIC is able to classify the two categories of outliers (Cat. 2 and Cat. 3) by analyzing the ranges of these two outliers in term of statistical frequency. The performance of the ratio-based AIC is 94.29\% DSR in 2D and 96.25\% in 3D data. This result is comparable to our recent adaboost SVM method \cite{wang2015absvm} for the AIC.

\end{enumerate}

The organization of the paper is as below. A literature review is given
in Section~II. Section~III is presented with the MK clustering tree, in
which its mathematics, outlier score, procedure and performance
evaluation will be addressed. Section~IV is presenting the modified MK
method for OD and AIC. The additional procedure with its mathematics,
performance evaluation will be mentioned. A conclusion is drawn in
Section~VI.

\section{Related Work}

\subsection{Five Categories of OD Methods}

There are lots of OD methods in literature \cite{chandola2007} that can be broadly
divided into five categories: statistical-based, distance-based,
density-based, clustering-based and learning-based approaches. A review
of each approach is delivered as below.

The \textbf{statistical approach,} including parametric (e.g.
correlation \cite{ngan2015comparative}, Gaussian mixture model with 93.78\% DSR \cite{lam2017naive})
or non-parametric (e.g. Dirichlet process mixture model (DPMM) \cite{ngan2012modeling}
with 96.67\% DSR \cite{ngan2015dpmm}, kernel density estimation (KDE) with 95.20\%
DSR \cite{ngan2015comparative}) methods, under an assumption that a dataset belongs to a
statistical distribution or probability model. Normal data occur in high
probability regions of the model, while outliers occur in the low
probability regions of the model. The first step is to determine a
suitable distribution model for the normal data points by carrying out a
hypothesis test. Then, it is assumed to follow the distribution and
apply a data point into the model. Lastly, if the point does not fit to
that model by a certain confidence level, then it is an outlier. This
approach will have a strong evidence solution and is fast in computation
time. However, it relies on the assumption of generated distribution and
may not be efficient in a high dimensional dataset. Also, it is hard to
choose the best hypothesis test to detect outliers.

The \textbf{distance-based approach} measures the proximity of each
object in the datasets in terms of distance such as $K$-nearest
neighbor (KNN) with 96.19\% DSR \cite{dang2015distance}. The assumption is that normal
data aggregated while outliers located far from their closest neighbors.
Knorr and Ng \cite{knorr2000distance} proposed a definition for an outlier: A data point
with at least a fraction $p$ lies greater than D from any pair of the
object identified as $DB(p,D) -$outlier, where the term
$DB(p,D) -$outlier stands for a distance-based outlier detected using
parameters $p$ and $D$. The calculation of parameters influenced to
the distance value. A data point with at least a fraction lies greater
than a threshold distance from any pair of the object identified as an
outlier. This approach discovers outlier effectively and this is
straight-forward for different kinds of data. But it fails when the data
points are distributed into several big clusters, in which each cluster
is far away from each other.

The \textbf{density-based approach} estimates the density of each data
point to the KNNs (e.g. local outlier factor \cite{ma2016density} with 93.5\% DSR).
Outlier lies in a neighborhood with low density while normal data are
located in a dense neighborhood. There are several ways to estimate the
density of an object. The basic one is the Local Outlier Factor (LOF)
proposed by Breunig et al. \cite{breunig2000lof}. In order to improve the efficiency
of LOF, an extended indicator are proposed such as connectivity-based
Outlier Factor (COF) proposed by Tang et al. \cite{tang2002enhancing} and local
correction integral (LOCI) proposed by Papadimitriou et al. \cite{papadimitriou2003loci}.
Recently, traffic flow signals expressed by quaternion-valued functions
\cite{wang2016quaternion} were used to detect outliers by LOF and an average of 97.83\%
DSR was achieved. The density-based approach is high interpretability
and accuracy as it explains a more detailed level of similarity. It is
weak at the data points are equally separated into several circular
loops with the same centroid, in which each loop is equally separated.

The \textbf{clustering-based approach} \cite{chandola2007,pamula2011outlier} means that data
points are firstly divided by a clustering algorithm, then any small
clusters or points far from large cluster centroids are deemed as
outliers. Under an assumption that a classifier with a given feature
space which could discern between normal and anomalous classes. The
testing phase is fast since one test needs to be compared against the
each computed model. One popular clustering algorithm is the k-means
algorithm (60.48\% DSR \cite{ngan2015dpmm}). The intra-cluster distance is
calculated and then it groups the inter-cluster distance of those points
less than the intra-cluster distance as clusters. The advantages of this
approach is the adaption of complex data and offering a method
efficiency, but the efficiency of the clustering approach is highly
dependent to the effectiveness of the chosen clustering algorithm to
form the cluster structure.

The \textbf{learning-based approach} includes support vector machine
(SVM) (with 59.61\% DSR \cite{ngan2015comparative}), Naïve Bayes classifier (with 93.78\%
DSR \cite{lam2017naive}), etc. It utilizes classifying rules to learn the features
of the data points and applies the trained results in the OD. One-class
SVM \cite{ngan2015comparative} aims to determine a region that only contains the normal
data points, and identify the outliers as the points outside the region.
The procedures are firstly using the training data as one-class and then
classifies whether the input data belongs to the same class of the
training data or not. However, this approach is the most time consuming
one because it requires time for parameter tuning and training. In
short, no special OD approach can tackle all distributions of data
points. Therefore, it has a research room to develop an effective OD
method for various data distributions.

In short, there are plenty OD methods but only a few outlier
classification methods are available in the literature, especially for
transportation domain.

\subsection{Comparison of Different Approaches}

\begin{table}[htbp]
\centering
\caption{Comparison of different approaches in computational cost and DSR.}
\label{tab:comparison}
\footnotesize
\begin{tabular}{>{\raggedright\arraybackslash}p{0.26\textwidth}>{\raggedright\arraybackslash}p{0.30\textwidth}>{\centering\arraybackslash}p{0.17\textwidth}>{\centering\arraybackslash}p{0.15\textwidth}}
\toprule
Approach & Method & Computational Complexity & DSR (874 data points) \\
\midrule
Statistical-based \cite{chandola2007,ngan2015dpmm} & Gaussian mixture model \cite{lam2017naive} & N/A & 93.78\% \\
& DPMM \cite{ngan2015dpmm} & N/A & 96.67\% \\
& KDE \cite{ngan2015comparative} & N/A & 95.2\% \\
Distance-based \cite{knorr2000distance} & Euclidean distance \cite{dang2015distance} & $O(n^2)$ & 96.19\% \\
Density-based \cite{breunig2000lof,tang2002enhancing,papadimitriou2003loci} & LOF \cite{ma2016density} & $O(n^2)$ & 93.5\% \\
Clustering-based \cite{chandola2007,pamula2011outlier} & $k$-means algorithm \cite{ngan2015dpmm} & $k$-means: $O(n)$ & 60.48\% \\
Learning-based \cite{ngan2015comparative,lam2017naive} & SVM \cite{ngan2015comparative} & $O(n)$ & 59.61\% \\
& Na\"ive Bayes classifier \cite{lam2017naive} & N/A & 93.78\% \\
\bottomrule
\end{tabular}
\end{table}

A comparison table of different methods of each approach is given in
Table~2. The mentioned OD methods are compared by two main factors,
time complexity and the experimental result. Afterward, the reliability
and stability would also be discussed.

Distance-based approach and density-based approach have quadratic
complexity while other approaches have linear complexity. Thus, their
computational time is higher than other approaches. By comparing the
accuracy of OD in the traffic, the DPMM method performs the best 96.67\%
DSR in a ten-fold cross validation. While the distance-based method
obtains second highest 96.19\% DSR \cite{dang2015distance}. The performance results in
statistical approach, distance-based approach and density-based approach
obtained over 90\% DSR which is high. Meanwhile, the previous clustering
based approach only achieved 60.48\% \cite{ngan2015dpmm}, it deserves an
investigation for improvement. Therefore, this research aims at
developing a new perspective of OD to resolve the limitation of the
clustering based approach in order to achieve a better performance.

\subsection{Outlier Analysis in Different Methods}

Distance-based approach \cite{dang2015distance} and density-based approach \cite{ma2016density} are
undergo evaluation on whole dataset in same time. Focus on the traffic
data, they have an average performance of 96.19\% and 93.5\% DSR
respectively. It is necessary to understand the OD ability and its
weaknesses in order to improve the indicative of true outliers. So here
come with the evaluation of this two methods.

\begin{figure}[htbp]
\centering
\begin{subfigure}[b]{0.32\textwidth}
\centering
\includegraphics[width=\textwidth]{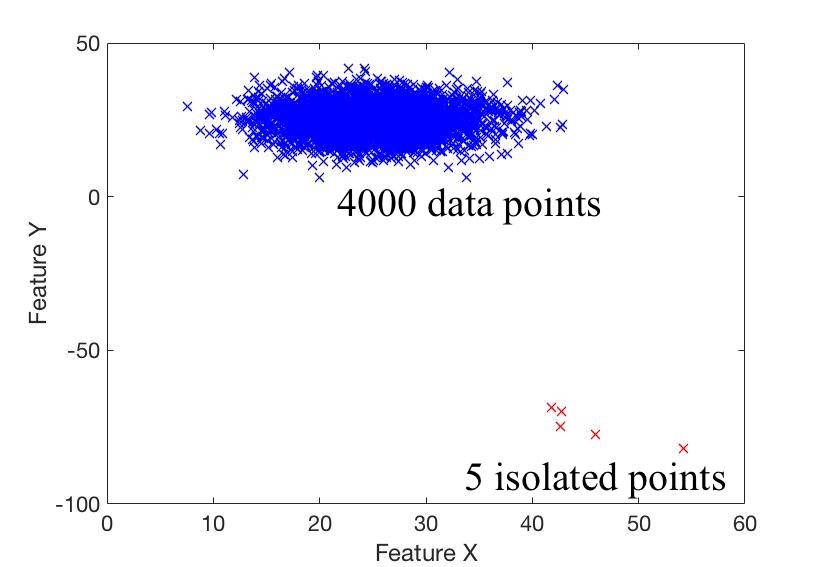}
\caption{A cluster and some distant outliers}
\end{subfigure}
\hfill
\begin{subfigure}[b]{0.32\textwidth}
\centering
\includegraphics[width=\textwidth]{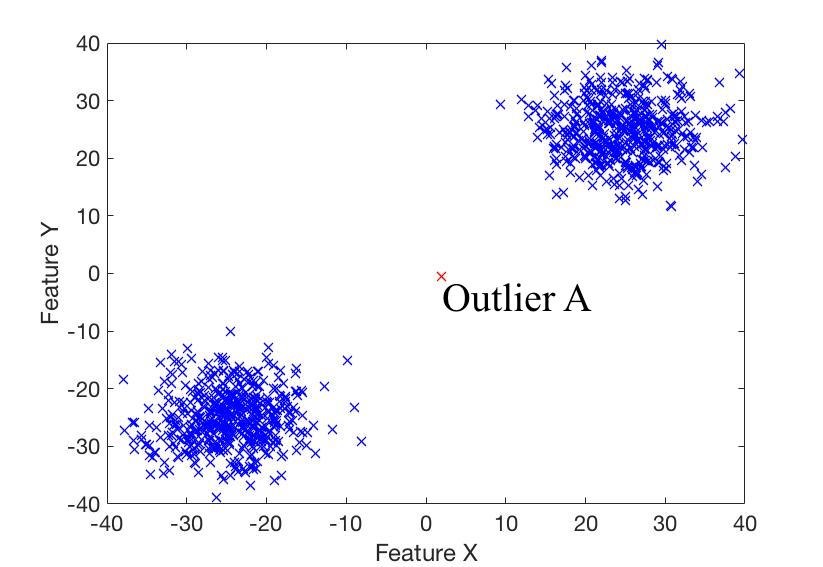}
\caption{An outlier between two clusters}
\end{subfigure}
\hfill
\begin{subfigure}[b]{0.32\textwidth}
\centering
\includegraphics[width=\textwidth]{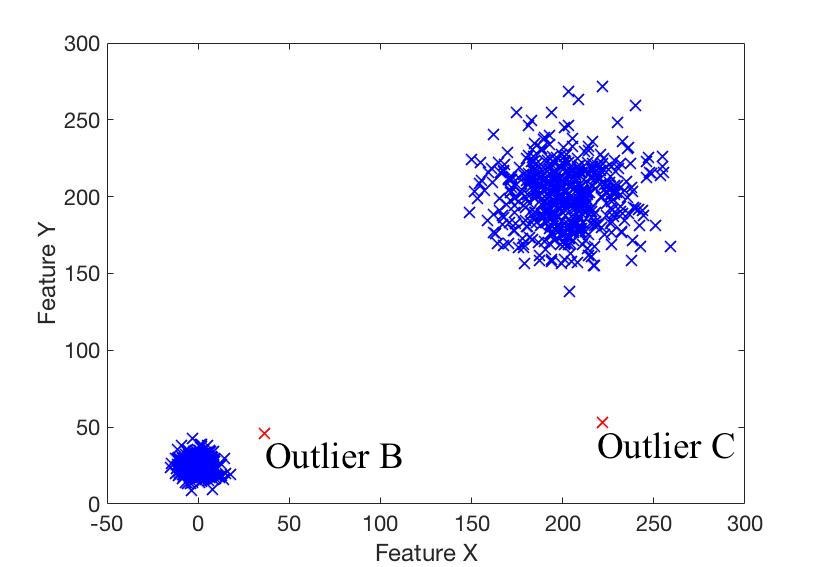}
\caption{Two clusters with two distant outliers}
\end{subfigure}
\caption{Three scenarios: (a) Successful case in the distance-based OD method: a cluster with some distant outliers, (b) Unsuccessful case in the distance-based OD method: an outlier between two clusters. (c) Successful case in the density-based OD method: two cluster with two distant outliers, this case is considered as a difficult one.}
\label{fig:fig3}
\end{figure}

\subsubsection{Distance-based Method}

The previous paper \cite{dang2015distance} tried on the KNN method on the traffic
dataset. It determines the outlier by the distance of neighborhoods in
data points. It have an assumption that outliers are far apart from its
neighbors. Distance-based method fails to detect non-dense neighborhoods
that they can only detect local outliers.

An example can clearly show the OD ability for distance-based method in
Fig.~3. Fig.~3(a) shows outliers far from a large cluster and Fig.~3(b)
shows a data point A at the middle of two clusters. Distance-based
method can classify the 5 outliers point as outliers in Fig.~3(a).
However, data point A in Fig.~3(b) cannot be detected by the KNN method
according to the assumption. It is close to the neighborhoods with
compare with distance between two clusters.

\subsubsection{Density-based Method}

The previous work \cite{ma2016density} used LOF algorithm to identity outliers. The
LOF algorithm is based on the relative density value, which is the
maximum distance of KNN. This method considered different cluster's
situation.

In the above figure (Fig.~3(c)), there are two cluster with different
density and data point B and C are outlier. For density-based method, it
can detect all outlier as the relative density value of this two points
will be extremely small. At the same time, there are no clear rule for
defining an outlier, if the distance threshold is small, it also
possible to have wrong detection on the sparser normal cluster. So that
the density-based method cannot settle the detection on vary local
cluster density.

\section{Node-based Modulo-k Clustering Tree for OD}

\subsection{Introduction}

The node-based MK clustering tree, based on a clustering tree and an
outlier score, is manipulated in a semi-supervised approach for OD. As
mentioned, this method synergies among three classical approaches:
clustering-based, distance-based and density-based methods. The process
of building a clustering tree is to screen out potential outliers and
the outlier score is measured by Euclidean distance and local outlier
factor which are inspired by the distance-based and density-based
methods, respectively. This section is regarded as Stage 1 in Fig.~2. An
idea map of the MK method is illustrated in Fig.~4 and its details will
be delivered as follows.

\begin{figure}[htbp]
\centering
\includegraphics[width=0.62\textwidth]{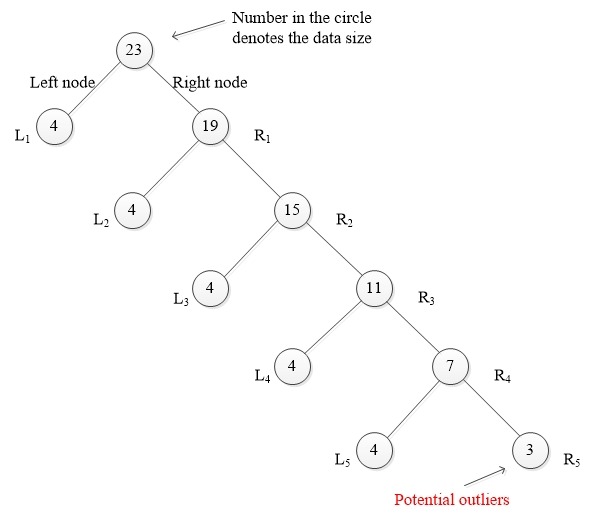}
\caption{An idea map of the MK clustering tree of 23 data points and a cluster size of 4 with 3 potential outliers. Clusters $L_{i=1,\ldots,5}$ are formed in the left nodes of the tree, clusters $R_{i=1,\ldots,5}$ are the remaining data points at each level's right nodes. The cluster process repeats until the remaining data points are less than 4.}
\label{fig:fig4}
\end{figure}

\subsection{MK Clustering Tree}

The idea of the MK clustering tree was come from isolation-based method
\cite{liu2012isolation}. It is a structure alike binary tree by separating a dataset
into two subsets. The separating condition was randomly selecting an
attribute and a split point in isolation-based method. As the outliers
are few and far from the normal points, it is easy to isolate out the
outliers. However, it is not feasible in our traffic data as the data
size is too small, the path length of each data point is similar.

The binary tree structure inspired us to apply in our proposed method. A
one-side binary tree structure is used and its idea is illustrated in
Fig.~4. One-side structure indicates that only right node spins out a
binary tree structure. The separating condition is defining a centroid
and partitioning $k$ closest data points as a cluster located in left
node. The remaining data points will locate in the right node and
recursively partitioning.

\subsection{Mathematics}

The mathematical model of the MK clustering tree is presented based on
the 2D PCA-proceeded data points (or denoted as $(x,y) -$coordinates).
This model is believed to be extendable to higher dimensional data.

\noindent\textbf{\textbf{Definition 1 (Potential Outlier).}}

Suppose there are $n$ data points in a dataset $X$ in a 2D or 3D
domain. A relationship between a cluster of \emph{k} data points and a
reminder $r$ for potential outliers in a modulo-\emph{k} tree is
defined as

\begin{equation}
n \equiv r \pmod{k}
\end{equation}

The number of layer can be calculated as

\begin{equation}
w = \frac{n-r}{k}
\end{equation}

\noindent\textbf{\textbf{Definition 2 (Centroid Point).}}

For a dataset $X$, there exists a centroid $c$ denoted the average
distance of any point $(x_{i},y_{i}) \in X$ where $i = 1,2\ldots n$.
$n$ is the total number of data points in the dataset $X$. The
coordinates $(c_{x},c_{y})$ of a centroid point $c\ $is defined as

\begin{equation}
c_x = \frac{\sum_{i=1}^{n} x_i}{n}
\end{equation}

\begin{equation}
c_y = \frac{\sum_{i=1}^{n} y_i}{n}
\end{equation}

There is an assumption that outliers are far from the centroid of all
data points and inliers are condensed to the centroid. The remaining
points in the last level are regarded to be the most distant to the
centroid and defined as potential outliers. Herein, OD will only be
performed on these points in order to speed up the computational time.

\noindent\textbf{\textbf{Definition 3 (Euclidean Distance between} $\mathbf{p}$ \textbf{and} $\mathbf{c}$\textbf{).}}

For a point $p$, the Euclidean distance between $p$ and centroid
$c$ is denoted as

\begin{equation}
d(p,c) = \lVert p-c \rVert
\end{equation}

\noindent\textbf{\textbf{Definition 4 (Local Outlier Factor).}}

Local outlier factor ($LOF$) \cite{breunig2000lof2} is used to estimate the local
density of all data points of right node at level
$g = 1,\ldots,\ w\ $of the clustering tree. The $LOF$ algorithm uses
reachability distance and local reachability distance. Reachability
distance $(r)$ is the true distance between a point $p$ and centroid
$c$. The equation is defined as

\begin{equation}
r(p) = \max\{d(p,a),\, d(c,a)\}, \quad \text{where } a \in X
\end{equation}

Local reachability distance (lrd) is the average reachability distance
of centroid.

\begin{equation}
\mathrm{lrd}(p) = \dfrac{1}{\left(\dfrac{\sum_{a \in X} r(p) - c}{N-1}\right)}
\end{equation}

where $N$ is the dataset size at the level $g$.

The equation of LOF is defined as

\begin{equation}
\mathrm{lof}(p) = \sum_{a \in X} \frac{\mathrm{lrd}(a)}{\mathrm{lrd}(p)}
\end{equation}

\noindent\textbf{\textbf{Definition 5 (Outlier Score).}}

For a potential outlier $q$, an outlier score is newly defined as

\begin{equation}
s(q) = \frac{\sum_{i=1}^{N} d(q) \cdot \mathrm{lof}(q)}{N}
\end{equation}

where $s(q)$ is the average of multiplication of Euclidean distance
$d(q)$ and $LOF$ $lof(q)$, $N$ defines as number of data points
of the right node at a level $g = 1,\ldots,\ w$, in which each level
has different centroids.

In our case, there will be 5 levels of 23 data points in one traffic
direction, which means the 5 centroids and potential outlier $q$ will
be calculated for the Euclidean distance and \emph{LOF}. A node
splitting process can be referred to \cite{wong2016modulok}.

\subsection{Outlier Score}

As mentioned in Section~II, different OD methods have diverse abilities.
After the failure of the distance-based and density-based OD are
observed, a new perspective of integrating both OD methods emerges. All
possible scenarios are listed out in Fig.~5 and interpreted for the
formulation of outlier score in our MK method.

\begin{figure}[htbp]
\centering
\begin{subfigure}[b]{0.32\textwidth}
\centering
\includegraphics[width=\textwidth]{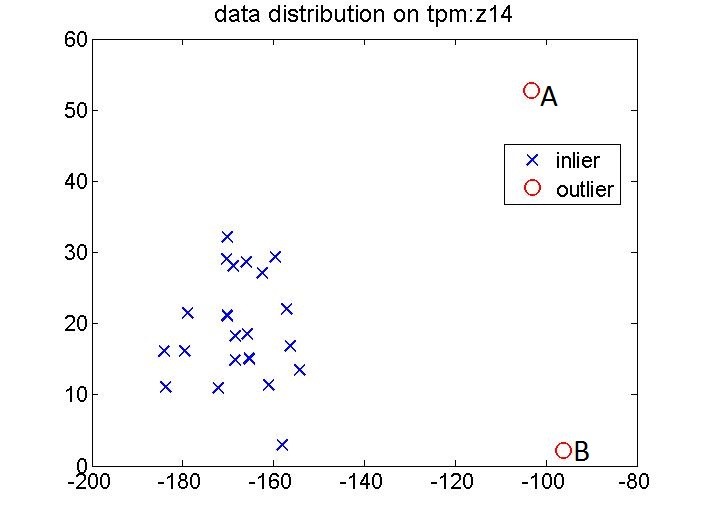}
\caption{Points A and B}
\end{subfigure}
\hfill
\begin{subfigure}[b]{0.32\textwidth}
\centering
\includegraphics[width=\textwidth]{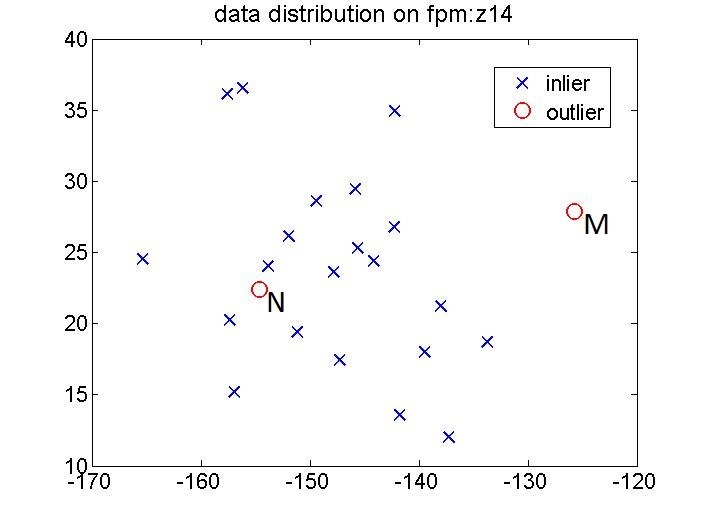}
\caption{Points M and N}
\end{subfigure}
\hfill
\begin{subfigure}[b]{0.32\textwidth}
\centering
\includegraphics[width=\textwidth]{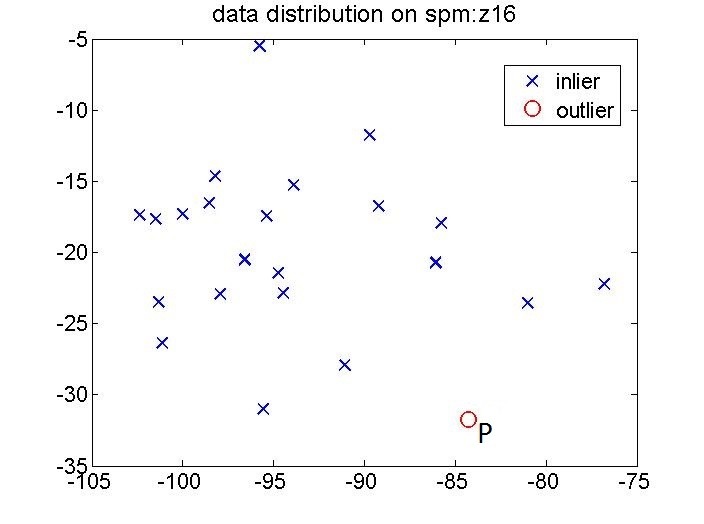}
\caption{Point P}
\end{subfigure}
\caption{Different possible scenarios for the MK method from the real traffic data in the 4-arm junction: (a) Points A and B with longer Euclidean distances and higher LOF values to other points; (b) Point M with similar Euclidean distance and higher LOF to other points, Point N with shorter Euclidean distance and lower LOF; (c) Point P with longer Euclidean distance and similar LOF.}
\label{fig:fig5}
\end{figure}

If both distance-based and density-based methods are applied, then both
Euclidean distance and LOF of the data points are calculated in each
dataset. In the distance-based method, the measurement of Euclidean
distance is the distance between the data points and the centroid of the
whole dataset. It is identified as an outlier if the point is distant
from the centroid. For LOF in the density-based method, it measures the
density. An outlier is said to be low density if it scattered from the
centroid of the whole dataset. A data point with high LOF value is
considered as an outlier.

In Fig.~5(a), the outliers A and B have a longer Euclidean distance and
higher LOF value compare to the inlier points. It is easy to detect the
outlier by these two method. In Fig.~5(b), the outlier M has a similar
Euclidean distance to the points at the periphery of the cluster, but
its LOF value is higher than other data points' ones. It can detect
outliers by the LOF method but not easy to detect by Euclidean distance
method. Similarly, for the outlier P in Fig.~5(c), it has a long
Euclidean distance, but the data points in this figure is evenly
distributed, which means the LOF value is similar to the nearby data
points. The Euclidean distance method may perform better in this
scenario. The last scenario is the outlier N in Fig.~5(b), it is an
outlier that with short Euclidean distance and low LOF value. The two
methods may get difficulty on detecting the outlier.

\begin{table}[htbp]
\centering
\caption{Different outliers in Euclidean distance and LOF value compared to other points in Fig.~5.}
\label{tab:outliers}
\begin{tabular}{lll}
\toprule
Outlier & Euclidean distance & LOF value \\
\midrule
A and B & Longer & Higher \\
M & Similar & Higher \\
P & Longer & Similar \\
N & Shorter & Lower \\
\bottomrule
\end{tabular}
\end{table}

The outlier performance in Euclidean distance and LOF value in different
scenarios is shown in Table~3. The assessment of the outlier
performance is compared to other data points in the dataset. Also, it is
assumed that all inliers in different dataset is close to the centroid
and gather as a cluster, therefore it is short Euclidean distance and
low LOF value. By observation, a new outlier score can be formulated as
the multiplication of Euclidean distance and LOF. This multiplication
operator can detect at least three scenarios of outlier (outlier A, B, M
and P).

\subsection{Semi-supervised Approach}

In our MK method, one traffic signal from each session in the traffic
data will be selected as a training set. The criteria of the training
set is the traffic direction should include outliers. The training set
determines an outlier score of a potential outlier and the corresponding
threshold. The remaining traffic signals are used as the testing set.

For the training set, the AM z3 and PM z8 signals are used from the AM
and PM sessions, respectively.

\subsubsection{Procedure}

The procedure of the semi-supervised MK method is depicted in Fig.~6.

The detail procedures of the MK method are as follows:

\begin{table}[htbp]
\centering
\caption{Procedure of the semi-supervised MK method.}
\label{tab:procedure}
\begin{tabular}{lp{0.82\textwidth}}
\toprule
Step & Description \\
\midrule
Step 1 & Input PCA-proceeded traffic data points. \\
Step 2 & Determine the parameter $k$ and start to build a related MK clustering tree. \\
Step 3 & The closest $k$ data points to the centroid will be screened out and placed on the left node of the tree. The remaining data points will be placed on its right node. \\
Step 4 & Repeat Step 3 for each level of the right node until the number of data points in the right node in the tree's particular level is less than $k$. The data points in the last level of right node will be considered as potential outliers. \\
Step 5 & Calculate the Euclidean distance and LOF of each level's centroid and potential outlier. \\
Step 6 & Define the threshold by calculating the outlier score of a training set. Compute the outlier score for each potential outlier and define as an outlier if the outlier score is more than the threshold. \\
Step 7 & Output the result. \\
\bottomrule
\end{tabular}
\end{table}

It is a two-stage process in the MK clustering based OD method. The
training stage is to construct clustering trees and calculate the
outlier score for potential outliers. The testing stage is to evaluate
the OD result.

\begin{figure}[htbp]
\centering
\includegraphics[width=0.55\textwidth]{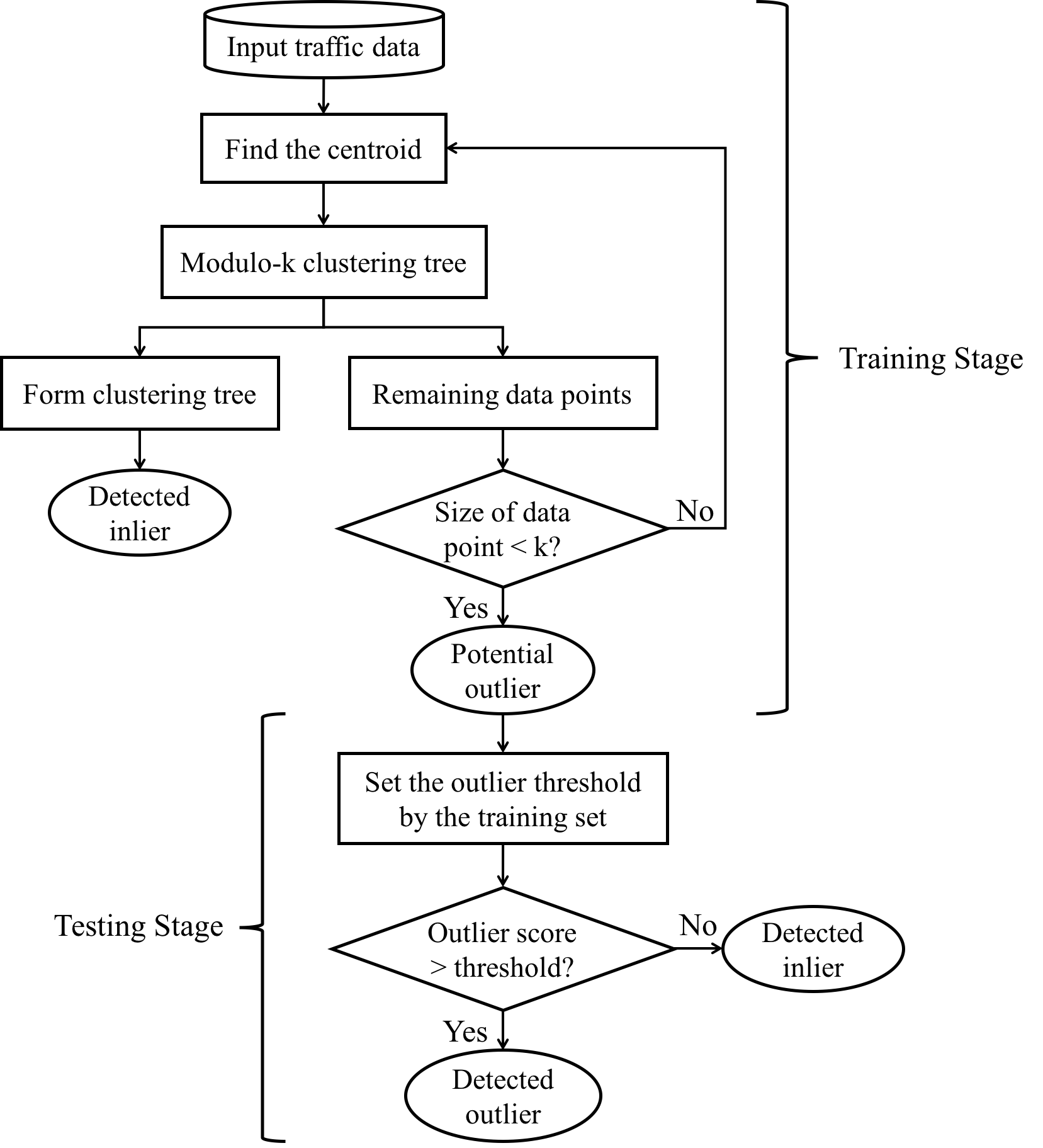}
\caption{The detailed flowchart of the semi-supervised MK method for OD.}
\label{fig:fig6}
\end{figure}

\subsubsection{Training Stage}

In the training stage, clustering trees are constructed by the nearest k
data points to the centroid and outlier score is calculated for the
training set. Details of the formulation of a MK clustering tree is
presented in Algorithm~1. Each cluster set is constructed using the
right node (i.e. subtree) of each level. There are two input parameters
in Algorithm~1, $M$ and $k$. The input matrix \emph{M} will be
renewed when every cluster's left node is formed. The new \emph{M} will
select the data points that formed in the left node in every level. The
number $k$ controls the number of data points in the left node in
every level.

\begin{center}
\fbox{\begin{minipage}{0.92\textwidth}
\textbf{Algorithm 1: Clustering tree $(M,k)$}\\
\vspace{0.4em}
\textbf{Inputs:} $M$: dataset, $k$: number of points in a cluster\\
\textbf{Output:} a one-side binary tree with left clusters $L_g$ and right clusters $R_g$, $g=1,2,\ldots,w$ is the corresponding level of the tree\\
1: determine a centroid $c$ of $M$\\
2: \textbf{while} not all points are clustered \textbf{do}\\
3: \quad \textbf{for} $i=1$ to size$(M)$ \textbf{do}\\
4: \quad \quad calculate Euclidean distance: $d(x_i) = \lVert x_i - c \rVert$\\
5: \quad \textbf{end for}\\
6: \quad any $k$ points closest to the centroid $c$ forms $L_g$ at level $g$\\
7: \quad start a new splitting at $R_g = R_{g+1} \bigvee L_{g+1}$\\
8: \quad \textbf{return} all points are clustered\\
9: \textbf{end while}\\
\end{minipage}}
\end{center}

\noindent\textit{Clustering tree size.}

In our case, with the known outlier's location, the maximum number of
outlier in each dataset is 3 (except 2 special cases: PM entry S and PM
DirDis Sl). Hence, the right node
at the last level is to classify any potential outliers less than 3.
Applying the dataset, $23 \equiv 3\ (mod\ 4)$, $k = 4$ is defined in
our experiment.

After that, the outlier score is calculated for the the latest remaining
data points which are also defined as potential outliers. The outlier
score includes elements of the Euclidean distance and LOF. Procedures of
determining the outlier score for thresholding are in Algorithm~2.

\begin{center}
\fbox{\begin{minipage}{0.92\textwidth}
\textbf{Algorithm 2: Outlier Score for threshold $(M', C)$}\\
\vspace{0.4em}
\textbf{Inputs:} $M'$: training dataset, $C$: dataset of every right node's centroid\\
\textbf{Output:} $T$: threshold\\
1: define potential outlier in training set $q \in M'$\\
2: define $c_g \in C$, where $g=1,2,\ldots,w$ is the related level in the tree\\
3: \textbf{if} $q$ is outlier\\
3: \quad Euclidean distance: $d(q) = \lVert q - c_g \rVert$\\
4: \quad local outlier factor: $\mathrm{lof}(q)$\\
5: \quad outlier score: $s(q) = \frac{\sum_{i=1}^{N} d(q)\,\mathrm{lof}(q)}{N}$, where $N$ is number of data points in the right node at level $g$\\
6: \textbf{end}\\
7: threshold: $T = \min(s)$ for all potential outliers\\
\end{minipage}}
\end{center}

In our case, $R_{5}$ is defined as the potential outlier set.
The data points are then for calculating the Euclidean distance and LOF
at every level's centroid. There are five centroids from the whole
dataset $M = R_{1}\bigvee L_{1}$, $R_{1}$, $R_{2}$,$\ R_{3}$ and
$R_{4}$, respectively. So, each potential outlier will
give 5 sets of data of the Euclidean distance and LOF. The outlier score
is the average of multiplication of the Euclidean distance and LOF to
every level's centroid.

Each timeslot contains one training set for determining the threshold.
The threshold is determined by the outlier score of the outliers in the
training set. If there are more than one outlier in the training set,
the minimum score of the outliers will be used. At the end of the
training stage, a clustering tree and threshold is ready to classify
inlier and outlier in the evaluation. The computational time of the
training stage is 0.0449s.

\subsubsection{Testing Stage}

In the testing stage, the outlier score of the testing set is computed
and OD is accomplished in this stage. Algorithm~3 illustrates the
details of detecting outlier in the testing set. In our case, the
testing set of 18 traffic signals is used in evaluation. The OD will
only perform on the potential outlier and those clustered points, where
in $L_{1}$, $L_{2}$, $L_{3}$ and $L_{4}$ will identity as
inlier. If the outlier score of the potential outlier is higher or equal
to the threshold, it will define as an outlier. The computational time
of the testing stage is 3.6135s for one session.

\begin{center}
\fbox{\begin{minipage}{0.92\textwidth}
\textbf{Algorithm 3: Outlier detection $(X', T)$}\\
\vspace{0.4em}
\textbf{Inputs:} $X'$: testing dataset, $T$: threshold\\
\textbf{Output:} labels of \{inlier, outlier\}\\
1: define potential outlier in testing set $x \in X'$\\
2: define $c_g \in C$, where $g=1,2,\ldots,w$ is the related level in the tree\\
2: \quad \textbf{for} every point in $X'$ \textbf{do}\\
3: \quad \quad Euclidean distance: $d(x) = \lVert x - c_g \rVert$\\
4: \quad \quad local outlier factor: $\mathrm{lof}(x)$\\
5: \quad \quad outlier score: $s(x) = \frac{\sum_{i=1}^{N} d(x)\,\mathrm{LOF}(x)}{N}$, where $N$ is number of data points in the right node at level $g$\\
4: \quad \quad \textbf{if} $s(x) > T$\\
5: \quad \quad \quad $x$ is outlier\\
6: \quad \quad \textbf{else} $x$ is inlier\\
7: \quad \textbf{end}\\
\end{minipage}}
\end{center}

\section{Modified MK Method}

\subsection{Limitations in the MK Method}

The MK method is firstly performed on the large-scale simulated traffic
data. However, the performance is not good enough. Having a deeper
investigation of the training set of the AM sessions and PM sessions,
their data distributions reveal the underlying reason. Fig.~7
illustrates the ground truth data distributions of the data sets `z17'
in the AM sessions and `z8' in the PM sessions.

The MK method is applied to deal the traffic dataset with `few and
different' outliers. For the large-scale simulated traffic data, the
proportion of outliers is increased and overlapped with large part to
inliers, i.e., there are 8\% of outliers to the total data size in the
AM sessions and 17\% of outliers to the total data size in the PM
sessions. In Fig.~7(a), Type-I outliers are located near inliers and
even surrounded by them. Although the Type-I outliers are separately
distributed inside many small inlier clusters, the MK method cannot
detect these so-called hidden outliers. Hence, the MK method is limited
to detect outliers which are far enough from the inliers only. An
improvement is needed for the MK method to deal with this scenario of
outliers like the large-scale simulate traffic data. For Fig.~7(b), the
categories of data points are equally distributed into three regions, in
which the threshold is not easy to define for detecting outlier. This
section is summarized as Stage 2 in Fig.~2.

\begin{figure}[htbp]
\centering
\begin{subfigure}[b]{0.48\textwidth}
\centering
\includegraphics[width=\textwidth]{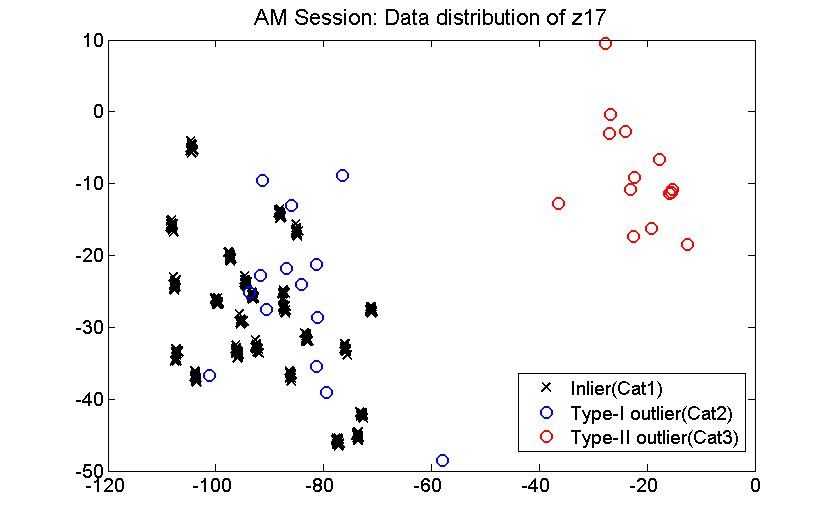}
\caption{Data distribution of z17 (AM)}
\end{subfigure}
\hfill
\begin{subfigure}[b]{0.48\textwidth}
\centering
\includegraphics[width=\textwidth]{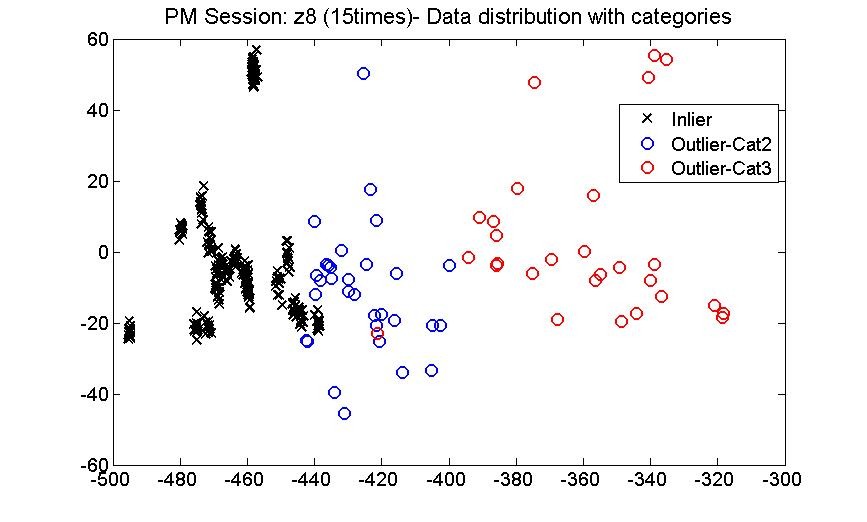}
\caption{Data distribution of z8 (PM)}
\end{subfigure}
\caption{Difficult scenarios from the extended 15-time 2D dataset: (a) z17 (AM), (b) z8 (PM). After proposing the modified MK method, the z17 (AM) and z8 (PM) data points are used for training.}
\label{fig:fig7}
\end{figure}

\subsection{Mathematics of Modified MK Method}

\noindent\textbf{\textbf{Definition 6 (Euclidean Distance between} $\mathbf{p}$ \textbf{and} $\mathbf{p}_{\mathbf{x}}$\textbf{).}}

For a point $p$ in the left-node, the Euclidean distance between $p$
and its $j^{th}$ nearest neighbour $p_{j}$ in the left node is
denoted as

\begin{equation}
d(p,p_j) = \lVert p-p_j \rVert
\end{equation}

In our case, $j = 1$ for the nearest neighbor.

\noindent\textbf{\textbf{Definition 7 (Detection Rule for Left Nodes)}}

For the point in left node, they are calculated the Euclidean distance
$d_{i}$, where $i = 1,2,\ldots,\ m$. $m$ is the total number of
data points in left node. The mean value $\mu_{d}$ and standard
deviation $\sigma$ is used to determine a point as inlier or outlier
by the following definitions,

\begin{equation}
\mu_d = \frac{\sum_{i=1}^{m} d_i}{m}
\end{equation}

\begin{equation}
\sigma = \sqrt{\frac{\sum_{i=1}^{m} (d_i-\mu_d)^2}{m}}
\end{equation}

\begin{equation}
\text{If } d_i \in (\mu_d - 2\sigma,\ \mu_d + 2\sigma), \text{ then } p_i \text{ is inlier; otherwise, } p_i \text{ is outlier.}
\end{equation}

$otherwise,\ \ p_{i}\ is\ outlier.$

The modified MK method maintains all procedure and setting in the MK
method, with only one post-processing step of measuring the Euclidean
distance (as above) based on the built MK clustering tree. An original
MK clustering tree (Fig.~4) is divided into one or more external left
nodes and one external right node. The original MK method directly
defined the data points in the external left node as inliers and the
external right node as potential outlier(s), in which an outlier is
determined by the outlier score. The modified MK method now extends the
original MK method by adding a KNN distance based method \cite{dang2015distance} to
detect hidden outliers from the inliers as shown in Fig.~8, especially
target for detecting the Type-I outliers.

The external left nodes are collected from each level of the cluster
tree. Our traffic dataset is assumed that it is conformed as a normal
distribution with 95\% interval of inliers. By the KNN distance based
method with $K = 1$, the closest Euclidean distance of each data point
is calculated. If one distance's value exceeds the upper bound of the
interval which is two standard deviations from the mean the respective
data point is considered as a hidden outlier.

\subsubsection{Procedure}

The detailed procedure of the modified MK method are displayed in Fig.~8. After a MK clustering tree is built, an additional procedure as a
post-processing step is proceeded. The outlier score and KNN
distance-based method are performed at the same time to detect outliers.

\begin{figure}[htbp]
\centering
\includegraphics[width=0.85\textwidth]{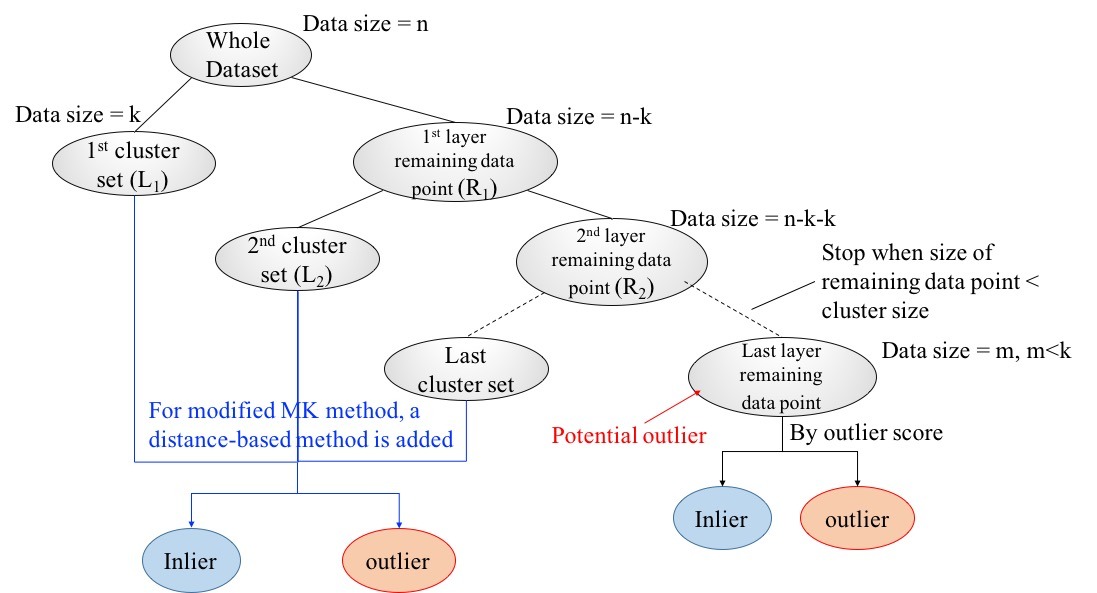}
\caption{The procedure of the modified MK method.}
\label{fig:fig8}
\end{figure}

\subsubsection{Semi-supervised Approach}

The modified MK method is still manipulated as a semi-supervised
approach. One traffic signal is selected as a training set. The
selection of the training signal is determined by data points of each
category should be located closely to each other and outliers can be
significantly classified by visual observations. The training set
determines an outlier score of the outlier and sets the threshold. The
remaining traffic signals are used as the testing set. For the
large-scale simulated traffic data, the AM DirDis Nl (z17) and PM Exit
N(z8) signals are used as the training set for the AM sessions and PM
sessions, respectively.

\subsection{Effect of the Thresholds Setting}

In Table~5, it shows the effect of the variation of the threshold
$K$. The $K$ nearest neighbor is set from 1 to 5 which are applied
on the external left nodes only. The best DSR result is 99.68\% when
$x$ is equal to 1. Based on the training of AM z17 signal, the
parameter $K\ $is set as 1. The threshold setting of the outlier score
in modified MK method is the same procedure as the original MK method.
It is set from 0 to 400 with an increase of 5 iteratively, and the
optimal point is obtained from the ROC curve.

\begin{table}[htbp]
\centering
\caption{Parameter training for $K$ for the external left nodes on dirdis nl (z17) in the modified MK method.}
\label{tab:threshold}
\begin{tabular}{lccccc}
\toprule
$K$ & 1 & 2 & 3 & 4 & 5 \\
\midrule
TP & 12 & 11 & 11 & 11 & 11 \\
FP & 0 & 0 & 0 & 0 & 0 \\
TN & 303 & 303 & 303 & 303 & 303 \\
FN & 1 & 2 & 2 & 2 & 2 \\
DSR & 315/316 & 314/316 & 314/316 & 314/316 & 314/316 \\
DSR (\%) & 99.68 & 99.37 & 99.37 & 99.37 & 99.37 \\
TPR (\%) & 92.31 & 84.62 & 84.62 & 84.62 & 84.62 \\
FPR (\%) & 0 & 0 & 0 & 0 & 0 \\
\bottomrule
\end{tabular}
\end{table}

\subsection{Performance Evaluation on Large-Scale Simulated Traffic Data}

\begin{table}[htbp]
\centering
\caption{Performance of all traffic data.}
\label{tab:performance}
\begin{tabular}{llccccc}
\toprule
& Dataset & DSR & PPV & NPV & TPR & FPR \\
\midrule
AM Sessions & 15 times 2D & 97.38\% & 91.56\% & 98.11\% & 78.62\% & 0.95\% \\
& 15 times 3D & 98.16\% & 97.16\% & 98.38\% & 81.31\% & 0.33\% \\
PM Sessions & 15 times 2D & 93.22\% & 90.50\% & 94.30\% & 69.44\% & 2.10\% \\
& 15 times 3D & 95.43\% & 96.78\% & 95.59\% & 76.15\% & 0.79\% \\
\bottomrule
\end{tabular}
\end{table}

A summary table for the performance of large-scale simulated traffic
data in 2D and 3D is given in Table~6. The method obtains an average
97.77\% DSR in the AM sessions and an average 94.33\% DSR in the PM
sessions. Detail performance are listed in Tables~9 and~10 of Appendix
A-I. A data plot expression on the good and poor performance of each
session in 2D and 3D large-scale simulated traffic data are given in
Fig.~9.

\begin{figure}[htbp]
\centering
\begin{subfigure}[b]{0.24\textwidth}
\centering
\includegraphics[width=\textwidth]{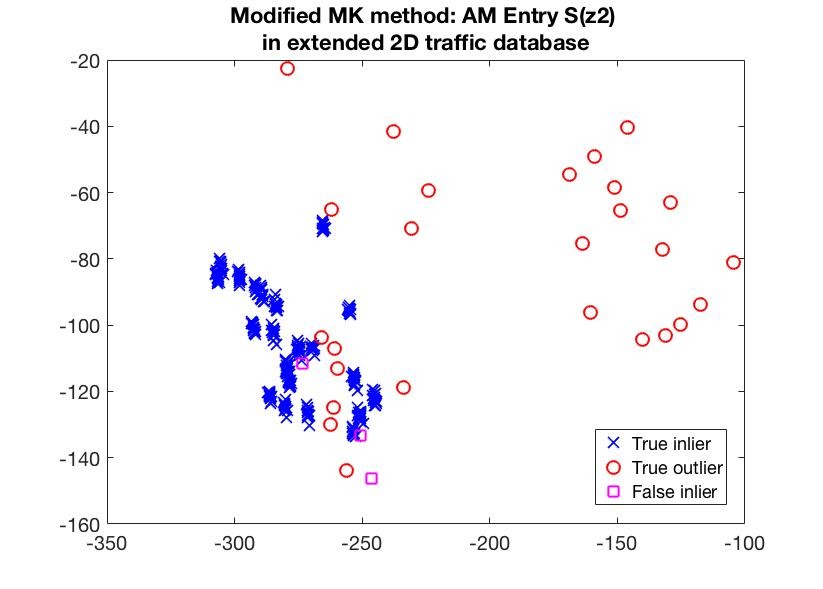}
\caption{z2 (AM), 99.13\% DSR}
\end{subfigure}
\hfill
\begin{subfigure}[b]{0.24\textwidth}
\centering
\includegraphics[width=\textwidth]{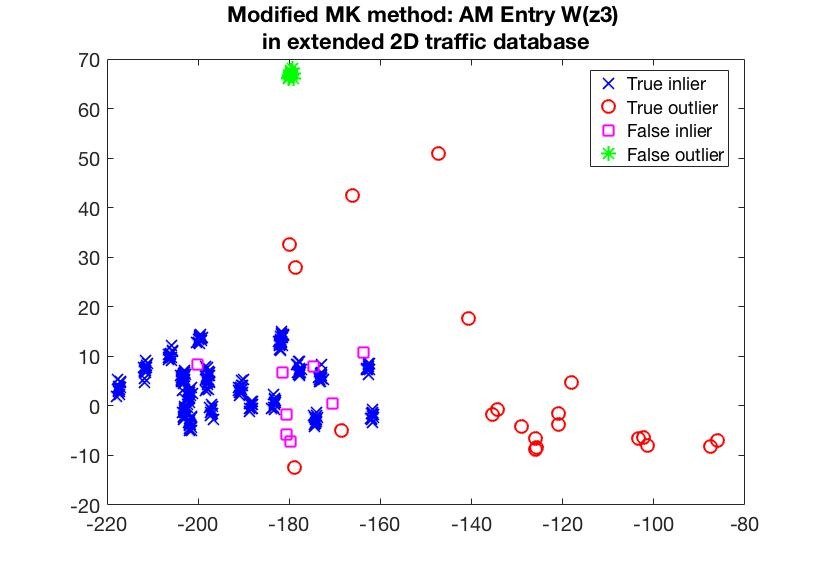}
\caption{z3 (AM), 93.62\% DSR}
\end{subfigure}
\hfill
\begin{subfigure}[b]{0.24\textwidth}
\centering
\includegraphics[width=\textwidth]{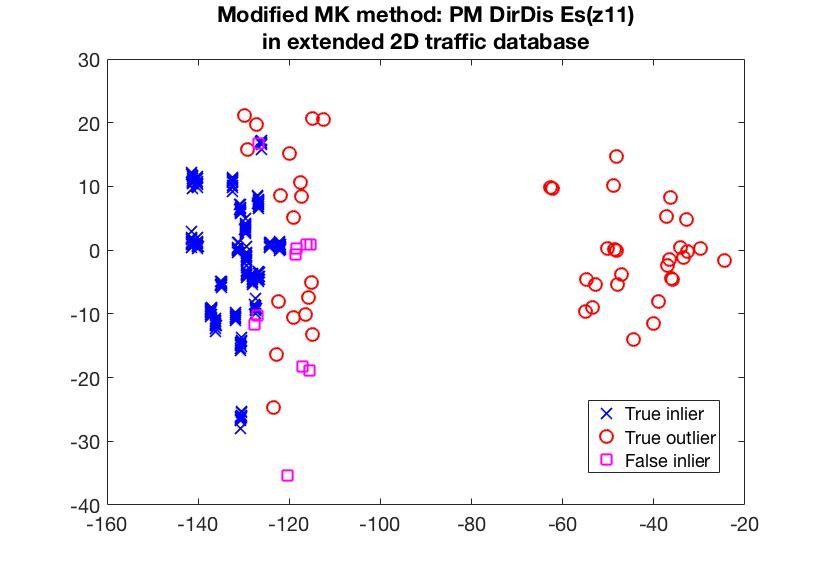}
\caption{z11 (PM), 97.10\% DSR}
\end{subfigure}
\hfill
\begin{subfigure}[b]{0.24\textwidth}
\centering
\includegraphics[width=\textwidth]{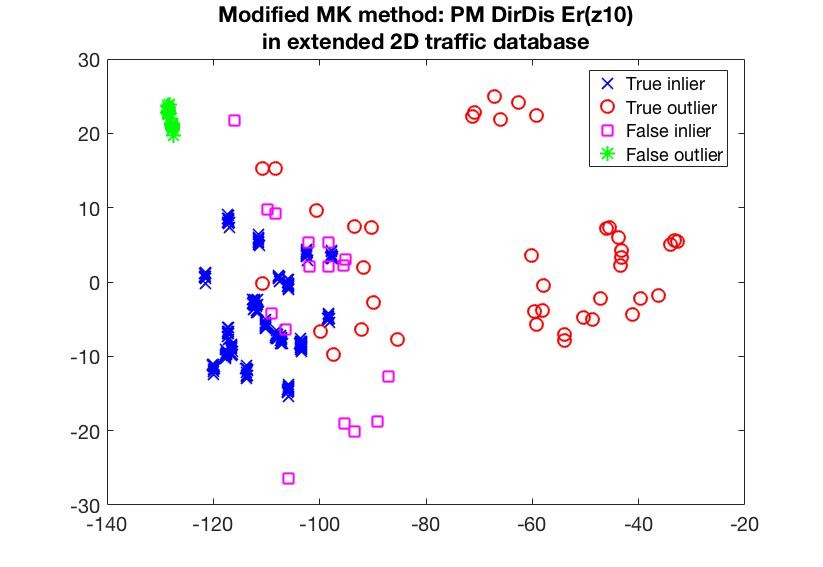}
\caption{z10 (PM), 88.99\% DSR}
\end{subfigure}
\hfill
\begin{subfigure}[b]{0.24\textwidth}
\centering
\includegraphics[width=\textwidth]{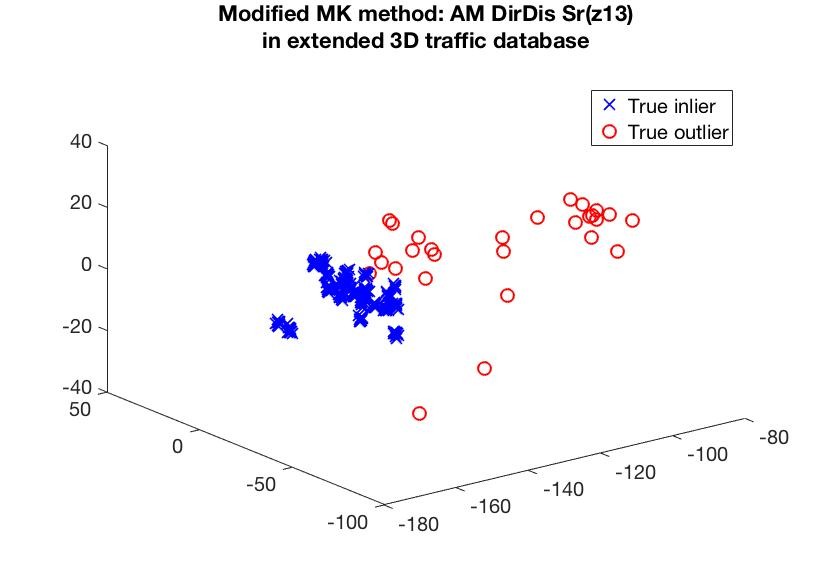}
\caption{z13 (AM), 100\% DSR}
\end{subfigure}
\hfill
\begin{subfigure}[b]{0.24\textwidth}
\centering
\includegraphics[width=\textwidth]{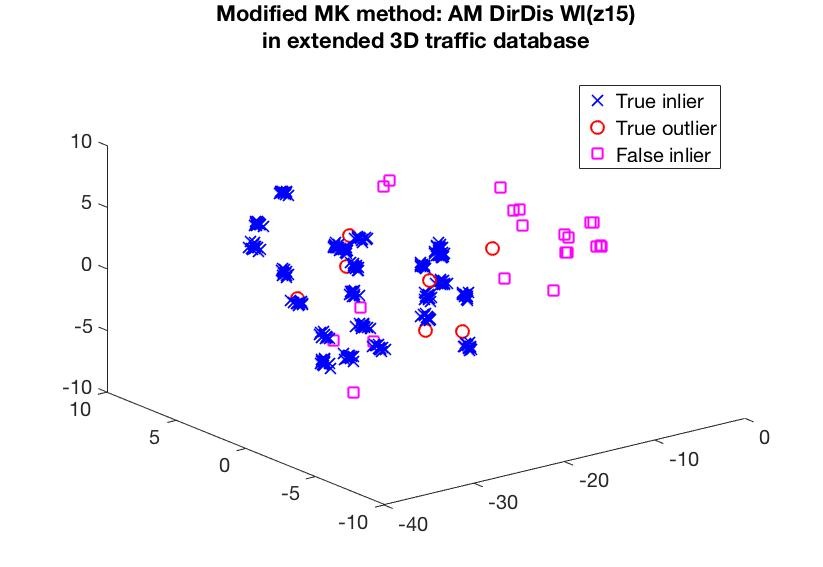}
\caption{z15 (AM), 93.91\% DSR}
\end{subfigure}
\hfill
\begin{subfigure}[b]{0.24\textwidth}
\centering
\includegraphics[width=\textwidth]{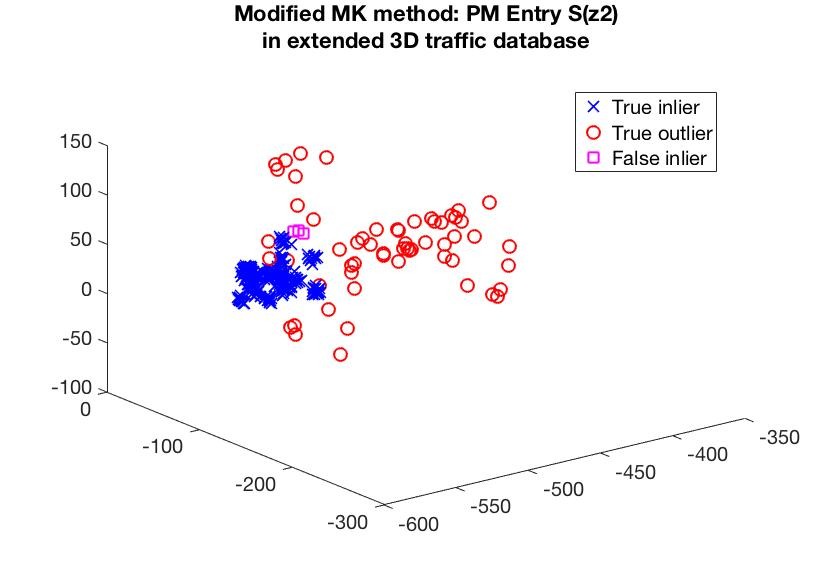}
\caption{z2 (PM), 99.13\% DSR}
\end{subfigure}
\hfill
\begin{subfigure}[b]{0.24\textwidth}
\centering
\includegraphics[width=\textwidth]{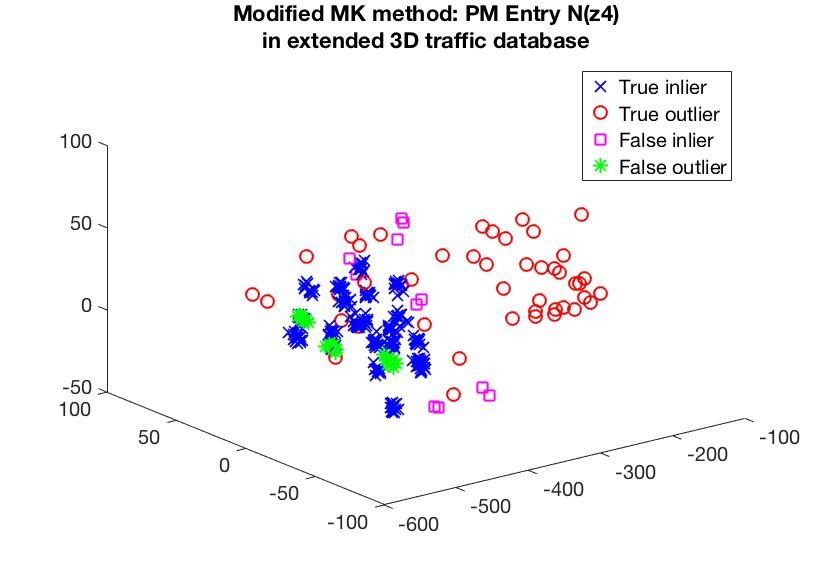}
\caption{z4 (PM), 87.25\% DSR}
\end{subfigure}
\caption{Examples of good and poor performance of the modified MK method for extended 2D and 3D traffic database: 345 datapoints (with ground-truth comparison). (a) Good performance of z2 (AM) (342/345=99.13\% DSR, 26 TP, 316 TN, 0 FP, 3 FN) (b) Poor performance of z3 (AM) (323/345=93.62\% DSR, 21 TP, 302 TN, 14 FP, 8 FN) (c) Good performance of z11 (PM) (335/345=97.10\% DSR, 46 TP, 289 TN, 0 FP, 10 FN) (d) Poor performance of z10 (PM) (307/345=88.99\% DSR, 40 TP, 267 TN, 22 FP, 16 FN) (a) Good performance of z13 (AM) (345/345=100\% DSR, 28 TP, 317 TN, 0 FP, 0 FN) (b) Poor performance of z15 (AM) (324/345=93.91\% DSR, 7 TP, 317 TN, 0 FP, 21 FN) (c) Good performance of z2 (PM) (342/345=99.13\% DSR, 58 TP, 284 TN, 0 FP, 3 FN) (d) Poor performance of z4 (PM) (301/345=87.25\% DSR, 45 TP, 256 TN, 33 FP, 11 FN)}
\label{fig:fig9}
\end{figure}

\section{Ratio-based AIC}

As the aforementioned modified MK method demonstrated good performance
in 15-time datasets (i.e. average 95.3\% DSR for 2D and average 96.80\%
DSR for 3D), this OD's output is ready for the outlier classification
(Stage 3 in Fig.~2). This section will present how the idea of the
ratio-based AIC method is generated upon the characteristics of the
extended 15-time dataset, for which is embedded a sophisticated and
unique data distribution compared to the original traffic dataset. The
details of the data observation and procedure of the ratio-based AIC are
presented as below.

\subsection{Data Distribution Observation of the Extended 15-time Dataset}

By investigating the ground truth data distribution in the AM and PM
sessions in both 2D and 3D datasets, the following observations on the
characteristic of the category of data points (see Table~1) can be
discovered.

\begin{enumerate}
\def\labelenumi{\arabic{enumi}.}
\item
 Each category of data points are located close to each other.
\item
 Type-I outliers are located closer to inliers while Type-II outliers
 are located far away from inliers compared with Type-I outlier.
\item
 Type-I outliers are spatially located between inliers and Type-II
 outliers.
\end{enumerate}

\subsection{Ratio-based AIC}

After OD, the detected inliers and outliers can be distinguished and
counted. A data-driven ratio-based on the output of the modified MK
method is proposed for the AIC. Its principle is to observe a nearby
data point's category labeling (inlier or detected outlier), the
detected outlier can be classified to one of three categories. For
instance, both Type-I and Type-II outliers can be counted and
represented in terms of a ratio of number of inlier to a number of
detected outlier. The training set is used to determine the ranges of
the ratio for the two categories: Type-I outlier and Type-II outlier.
Fig.~10(a) shows the detected inlier-and-outlier labeling after the MK
method. The cross sign means inliers (Cat. 1) and the triangle sign
indicates detected outliers (Cat. 2 and Cat. 3). In contrast, Fig.~10(b)
shows that the ground truth labels of 3 categories of data (Fig.~10(b)),
in which Type-I outliers (Cat. 2) are surrounded with lot of cross signs
of inliers (Cat. 1) and a few red circle signs of Type-II outliers (Cat.
3). For Type-II outliers (Cat. 3), they are surrounded by all blue
circles of Type-I outliers (Cat. 2) in the ideal case with no false
detection in the OD. The mathematics of the ratio-based AIC are given as
follows.

\begin{figure}[htbp]
\centering
\begin{subfigure}[b]{0.48\textwidth}
\centering
\includegraphics[width=\textwidth]{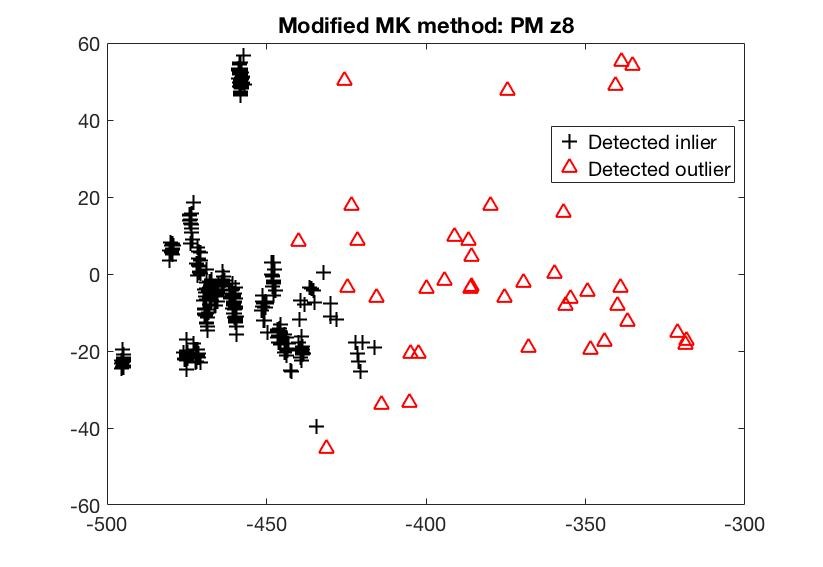}
\caption{Detected labels after the modified MK method}
\end{subfigure}
\hfill
\begin{subfigure}[b]{0.48\textwidth}
\centering
\includegraphics[width=\textwidth]{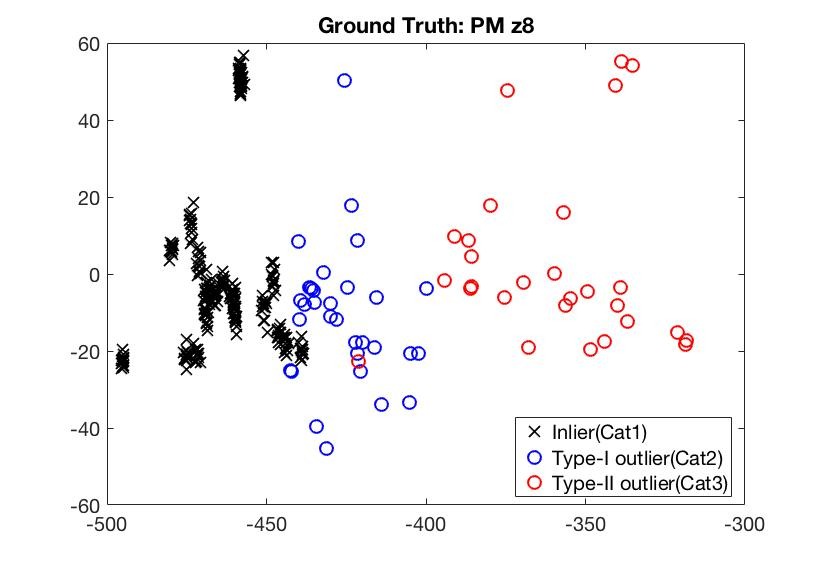}
\caption{Ground truth labels of 3 categories}
\end{subfigure}
\caption{(a) Detected inlier-and-outlier labels for z8 (PM); (b) ground truth labels of 3 categories.}
\label{fig:fig10}
\end{figure}

\noindent\textbf{\textbf{Definition 8 (Inlier-and-outlier Ratio)}}

For any detected outlier $e$ in the dataset, an inlier-and-outlier
(IO) ratio $r_{e}$ surrounding $e$ can be defined as the number of
inliers to the number of outliers. Suppose it is counted with \emph{n}
nearest points ${\{ q_{i}\}}_{i = 1,\ldots,n}$ for the ratio
$r_{e}$. Previously, \emph{n} is the total number of detected outliers
in OD. Now, these \emph{n} nearest points' labels are summed up to
calculate the ratio.

\begin{equation}
\mathrm{freq(inlier)} = \sum_{j=1}^{n} q_j, \quad q_j = \begin{cases} 1 & \text{if } q_j \text{ is detected inlier} \\ 0 & \text{otherwise} \end{cases}
\end{equation}

\begin{equation}
\mathrm{freq(outlier)} = \sum_{j=1}^{n} q_j, \quad q_j = \begin{cases} 1 & \text{if } q_j \text{ is detected outlier} \\ 0 & \text{otherwise} \end{cases}
\end{equation}

\begin{equation}
r_e = \mathrm{freq(inlier)} : \mathrm{freq(outlier)}
\end{equation}

\noindent\textbf{\textbf{Definition 9 (Classification Rule for the Range of Ratio)}}

A range of the IO ratio is defined to classify one of two categories
(i.e. Cat. 2 and Cat. 3) for a detected outlier $q$. This is defined
as follows.

\begin{equation}
\text{If } r_{\min}^{1} \le r_q \le r_{\max}^{1} \le \infty, \text{ then } q \text{ is Type-I outlier} \quad \text{(Cat.\ 2)}
\end{equation}

\begin{equation}
\text{If } 0 \le r_{\min}^{2} \le r_q \le r_{\max}^{2}, \text{ then } q \text{ is Type-II outlier} \quad \text{(Cat.\ 3)}
\end{equation}

where $r_{q}$ is the ratio of number of inliers to number of outliers
for the point $q$. The minimum ratio $r_{\min}^{1}$ and the maximum
ratio $r_{\max}^{1}$ of Type-I outlier as well as the minimum ratio
$r_{\min}^{2}$ and the maximum ratio $r_{\max}^{2}$ of Type-II
outlier are obtained in the training set. In short, this relation holds
to express the intervals of the Type-I and Type-II outliers,

\begin{equation}
0 \le r_{\min}^{2} \le r_{\max}^{2} \le r_{\min}^{1} \le r_{\max}^{1} \le \infty
\end{equation}

In practice, the signals `z17' in the AM sessions and `z8' in the PM
sessions are used to obtain the ratios in training, each signal offers
different ratios. Herein, two categories of outliers lie in specific
ranges. For instance, the ranges of Type-II and Type-I outliers in `z17'
are $\lbrack 0,\ 1\rbrack,\ \lbrack 7.6,\infty\rbrack$, respectively.
In `z8', the ranges of Type-II and Type-I outliers are
$\lbrack 0,\ 0.65\rbrack,\ \lbrack 1,\infty\rbrack$, respectively.

In our case, the Type-I outliers (Cat. 2) lie inclusively between 1 to
infinity while the range of ratio for Type-II outliers (Cat. 3) are with
0 to 1. A graphical representation for the classification criteria in
the IO ratios for two categories of outliers is shown in Fig.~11. This
ratio-based approach is data driven to our traffic database with three 3
overlapped categories. Regarding any data distribution similar to our
traffic database, the new dataset can be treated with the ratio-based
AIC by modifying an appropriate boundary setting.

\begin{figure}[htbp]
\centering
\includegraphics[width=0.78\textwidth]{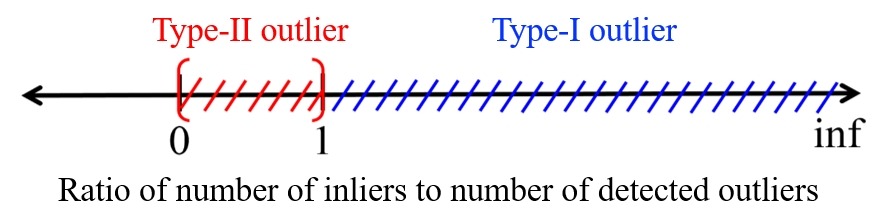}
\caption{Idea of the range of the IO ratio for different types of outliers.}
\label{fig:fig11}
\end{figure}

\subsection{Procedure of the Ratio-based AIC}

Procedure of the semi-supervised ratio-based AIC is depicted in the
Phase 3 of Fig.~2. Parameter setting of the ratio-based AIC is discussed
below.

\subsubsection{Parameter Setting}

The number of data points relevant for calculating the IO ratio depends
on the total number of detected outliers. As the outliers are
geometrically clustered with a specific pattern or shape, the two
categories of outliers are intercepted and overlapped with each category
naturally. It is very challenging to use a geometric way to separate
them. However, since the OD offered the exact number of detected
outliers, the IO ratio can provide a clearer boundary for the two
categories of outliers in a statistical point of view. In evaluation, a
total of 345 data points in one signal was used as a training set to
generate an accurate ratio. No five-folded and ten-folded validation has
been implemented because they will lead to undertraining with a smaller
portion of training data points in one signal.

\subsection{AIC Performance Evaluation}

Table~7 shows the average DSR results in the ratio-based AIC. The detailed experimental results can be referred to Appendix~A-I (Tables~9 and~10). The previous DSR results in the modified MK OD are also presented in the table. No matter for 15-time extended 2D and 3D datasets, the DSRs have a decrease of 1\% for all from OD to AIC. However, all DSRs in the AIC are still above 92\%. A summary of the AIC classification result represented by confusion matrices is given in Table~8, for which the detailed results are presented in Appendix~A-II (Tables~11--14). The rows of categories are representing the AIC output and the columns of categories are representing the ground truth labels. For the boxes highlighted with green color, they are the number of data points correctly classified. The confusion matrices show that the ratio-based AIC performs better in the 3D database than the 2D database with more accurate classification for 3 categories.

\begin{table}[htbp]
\centering
\caption{Summary results of AIC on 2D and 3D databases.}
\label{tab:aic-summary}
\begin{tabular}{llcc}
\toprule
Sessions & Dataset & DSR for OD & DSR for AIC \\
\midrule
AM & 15 times 2D & 97.38\% & 96.36\% \\
& 15 times 3D & 98.16\% & 97.89\% \\
PM & 15 times 2D & 93.22\% & 92.21\% \\
& 15 times 3D & 95.43\% & 94.61\% \\
\bottomrule
\end{tabular}
\end{table}

\begin{table}[htbp]
\centering
\caption{A summary of confusion matrices of AIC on 2D and 3D databases.}
\label{tab:confusion-summary}
\begin{tabular}{@{}lccc@{\hspace{1.2em}}lccc@{}}
\toprule
\multicolumn{4}{c}{2D AM sessions} & \multicolumn{4}{c}{2D PM sessions} \\
C & 1 & 2 & 3 & C & 1 & 2 & 3 \\
\midrule
1 & \cellcolor[HTML]{C5E0B3}314 & 5 & 1 & 1 & \cellcolor[HTML]{C5E0B3}282 & 14 & 3 \\
2 & 2 & \cellcolor[HTML]{C5E0B3}9 & 3 & 2 & 6 & \cellcolor[HTML]{C5E0B3}14 & 2 \\
3 & 1 & 0 & \cellcolor[HTML]{C5E0B3}10 & 3 & 0 & 1 & \cellcolor[HTML]{C5E0B3}23 \\
\midrule
\multicolumn{4}{c}{3D AM sessions} & \multicolumn{4}{c}{3D PM sessions} \\
C & 1 & 2 & 3 & C & 1 & 2 & 3 \\
\midrule
1 & \cellcolor[HTML]{C5E0B3}316 & 4 & 1 & 1 & \cellcolor[HTML]{C5E0B3}285 & 10 & 3 \\
2 & 1 & \cellcolor[HTML]{C5E0B3}10 & 1 & 2 & 3 & \cellcolor[HTML]{C5E0B3}19 & 2 \\
3 & 0 & 0 & \cellcolor[HTML]{C5E0B3}12 & 3 & 0 & 0 & \cellcolor[HTML]{C5E0B3}23 \\
\bottomrule
\end{tabular}
\end{table}

\subsection{Comparison with AB-SVM Method}

Previously, the large scale simulated traffic data have been
investigated by the Adaptive Boosting Support Vector Machines (AB- SVM)
method \cite{wang2015absvm} with more than 92\% classification accuracy in our
earlier work. Adaptive boosting \cite{nguyen2016combining} is popular in heterogenetic
ensemble learning and SVM \cite{taherzadeh2016sequence} is useful for classifying different
classes. When the AB-SVM method with the liner kernel SVM was evaluated
by a five-fold validation in each signal, it achieved 98.37\% DSR and
98.44\%DSR in the AM and PM sessions, respectively. On the contrary, the
ratio-based method is trained by one signal only and all other signals
(i.e. 18 traffic signals) belong to the testing set. An overview of one
traffic signal is enough to calculate the IO ratio for the boundary
determination to classify two outlier categories. If a five-fold or
ten-fold validation is implemented, the quantity of the testing samples
is too small which affects the classification result in the ratio
calculation. So, the five-fold and ten-fold validation is not
appropriate for the ratio-based AIC method and we should avoid the
undertraining.

\section{Conclusion}

This paper proposed the node-based MK clustering based OD into three
phases: Phase 1 presented the original MK method with large-scale
traffic data in a semi-supervised approach. The concept of clustering
implemented one-side binary tree structure is demonstrated. It takes
advantage on picking outliers in an effective and efficiency way. This
enables the OD focusing on the potential outlier dataset only. Phase 2
has suggested a modified MK method evaluated with an extended large
scale traffic data. It is improved to deal with local outliers which is
originally hidden in the inlier region, especially for the large
dataset. The modified MK method is evaluated with the extended large
scale traffic data with overall DSRs for are 95.30\% and 96.80\% in the
2D and 3D datasets, respectively. Phase 3 is the AIC, a ratio-based
method, proposed after the modified MK method. It can classify detected
outliers into 3 categories. The classification rates of the modified MK
method are 94.29\% and 96.25\% for the 2D and 3D datasets, respectively.

\section*{Acknowledgment}

This research was supported by the grants of Hong Kong RGC GRF: 12201814,
HKBU FRG/14-15/054, HKBU FRG/15-16/002.

\appendix

\section{Performance of the Modified MK Method on AIC}

\begin{table}[htbp]
\centering
\small
\caption{Performance of the ratio-based AIC for 2D data (15 times).}
\label{tab:a1}
\begin{tabular}{lcc@{\hspace{1.5em}}lcc}
\toprule
\multicolumn{3}{c}{AM Session (15 times 2D)} & \multicolumn{3}{c}{PM Session (15 times 2D)} \\
Signal & DSR-OD & DSR-AIC & Signal & DSR-OD & DSR-AIC \\
\midrule
1 & 98.26\% & 98.26\% & 1 & 93.33\% & 93.33\% \\
2 & 99.13\% & 99.13\% & 2 & 95.36\% & 92.75\% \\
3 & 93.62\% & 88.99\% & 3 & 95.65\% & 95.07\% \\
4 & 95.07\% & 91.88\% & 4 & 86.67\% & 84.93\% \\
5 & 98.55\% & 98.26\% & 5 & 95.94\% & 95.65\% \\
6 & 98.84\% & 98.84\% & 6 & 90.14\% & 87.25\% \\
7 & 97.39\% & 96.81\% & 7 & 94.49\% & 94.49\% \\
8 & 98.55\% & 98.55\% & 9 & 95.07\% & 95.07\% \\
9 & 97.68\% & 97.68\% & 10 & 88.99\% & 88.41\% \\
10 & 98.26\% & 98.26\% & 11 & 97.10\% & 97.10\% \\
11 & 96.23\% & 94.78\% & 12 & 93.33\% & 93.33\% \\
12 & 94.78\% & 91.59\% & 13 & 88.99\% & 88.12\% \\
13 & 98.84\% & 98.55\% & 14 & 95.65\% & 95.36\% \\
14 & 97.97\% & 97.97\% & 15 & 89.57\% & 86.96\% \\
15 & 97.97\% & 97.97\% & 16 & 93.33\% & 91.30\% \\
16 & 95.07\% & 90.72\% & 17 & 94.78\% & 94.78\% \\
18 & 97.97\% & 97.97\% & 18 & 93.62\% & 93.62\% \\
19 & 98.55\% & 98.26\% & 19 & 95.94\% & 95.94\% \\
Average & 97.38\% & 96.36\% & Average & 93.22\% & 92.21\% \\
\bottomrule
\end{tabular}
\end{table}

\begin{table}[htbp]
\centering
\small
\caption{Performance of the ratio-based AIC for 3D data (15 times).}
\label{tab:a2}
\begin{tabular}{lcc@{\hspace{1.5em}}lcc}
\toprule
\multicolumn{3}{c}{AM Session (15 times 3D)} & \multicolumn{3}{c}{PM Session (15 times 3D)} \\
Signal & DSR-OD & DSR-OC & Signal & DSR-OD & DSR-OC \\
\midrule
1 & 99.13\% & 99.13\% & 1 & 96.81\% & 96.81\% \\
2 & 97.68\% & 97.68\% & 2 & 99.13\% & 97.39\% \\
3 & 100\% & 100\% & 3 & 96.52\% & 95.94\% \\
4 & 94.78\% & 90.72\% & 4 & 87.25\% & 79.13\% \\
5 & 98.55\% & 98.55\% & 5 & 97.68\% & 97.68\% \\
6 & 98.84\% & 98.84\% & 6 & 96.81\% & 95.94\% \\
7 & 98.26\% & 97.68\% & 7 & 95.94\% & 95.94\% \\
8 & 98.84\% & 98.84\% & 9 & 95.65\% & 95.65\% \\
9 & 97.97\% & 97.97\% & 10 & 97.10\% & 97.10\% \\
10 & 99.13\% & 99.13\% & 11 & 97.39\% & 97.39\% \\
11 & 95.94\% & 95.94\% & 12 & 96.23\% & 96.23\% \\
12 & 98.55\% & 98.55\% & 13 & 88.41\% & 87.83\% \\
13 & 100\% & 100\% & 14 & 97.97\% & 97.97\% \\
14 & 98.55\% & 98.55\% & 15 & 88.41\% & 87.83\% \\
15 & 93.91\% & 93.91\% & 16 & 95.94\% & 95.36\% \\
16 & 97.97\% & 97.68\% & 17 & 96.23\% & 96.23\% \\
18 & 99.71\% & 99.71\% & 18 & 97.97\% & 97.97\% \\
19 & 99.13\% & 99.13\% & 19 & 96.23\% & 96.23\% \\
Average & 98.16\% & 97.89\% & Average & 95.43\% & 94.61\% \\
\bottomrule
\end{tabular}
\end{table}

In the AM sessions of the 2D traffic data, z16 has a decrease of 5\% DSR
in AIC performance. In the 3D traffic data, the signal z4 in PM Session
has a decrease of 8\% DSR.

\section{Performance of the Modified MK Method on AIC in Confusion Matrices}

Tables~11--14 show the confusion matrices for all 2D and 3D large scale
simulated traffic data. The rows of category represent the AIC output
and the columns of category represent the ground truth. For the boxes
highlighted with green, they are the number of data point correctly
classified.

\begin{landscape}
\begin{longtable}{l@{\hspace{0.4em}}*{4}{crrr}@{\hspace{0.4em}}}
\caption{Confusion matrices of ratio-based AIC in the AM sessions in 2D data.} \label{tab:a3} \\
\toprule
\endfirsthead
\caption[]{Confusion matrices of ratio-based AIC in the AM sessions in 2D data. (continued)} \\
\toprule
\endhead
\bottomrule
\endfoot
\multicolumn{1}{l}{Entry} & \multicolumn{4}{c}{E (z1)} & \multicolumn{4}{c}{S (z2)} & \multicolumn{4}{c}{W (z3)} & \multicolumn{4}{c}{N (z4)} \\
& C & 1 & 2 & 3 & C & 1 & 2 & 3 & C & 1 & 2 & 3 & C & 1 & 2 & 3 \\
\midrule
 & 1 & \cellcolor[HTML]{C5E0B3}317 & 6 & 0 & 1 & \cellcolor[HTML]{C5E0B3}316 & 3 & 0 & 1 & \cellcolor[HTML]{C5E0B3}302 & 8 & 0 & 1 & \cellcolor[HTML]{C5E0B3}303 & 4 & 0 \\
 & 2 & 0 & \cellcolor[HTML]{C5E0B3}8 & 0 & 2 & 0 & \cellcolor[HTML]{C5E0B3}12 & 0 & 2 & 0 & \cellcolor[HTML]{C5E0B3}5 & 14 & 2 & 13 & \cellcolor[HTML]{C5E0B3}11 & 11 \\
 & 3 & 0 & 0 & \cellcolor[HTML]{C5E0B3}14 & 3 & 0 & 0 & \cellcolor[HTML]{C5E0B3}14 & 3 & 14 & 2 & \cellcolor[HTML]{C5E0B3}0 & 3 & 0 & 0 & \cellcolor[HTML]{C5E0B3}3 \\
\midrule
\multicolumn{1}{l}{Exit} & \multicolumn{4}{c}{E (z5)} & \multicolumn{4}{c}{S (z6)} & \multicolumn{4}{c}{W (z7)} & \multicolumn{4}{c}{N (z8)} \\
& C & 1 & 2 & 3 & C & 1 & 2 & 3 & C & 1 & 2 & 3 & C & 1 & 2 & 3 \\
\midrule
 & 1 & \cellcolor[HTML]{C5E0B3}317 & 5 & 0 & 1 & \cellcolor[HTML]{C5E0B3}317 & 4 & 0 & 1 & \cellcolor[HTML]{C5E0B3}316 & 8 & 1 & 1 & \cellcolor[HTML]{C5E0B3}317 & 5 & 0 \\
 & 2 & 0 & \cellcolor[HTML]{C5E0B3}9 & 1 & 2 & 0 & \cellcolor[HTML]{C5E0B3}10 & 0 & 2 & 0 & \cellcolor[HTML]{C5E0B3}7 & 2 & 2 & 0 & \cellcolor[HTML]{C5E0B3}9 & 0 \\
 & 3 & 0 & 0 & \cellcolor[HTML]{C5E0B3}13 & 3 & 0 & 0 & \cellcolor[HTML]{C5E0B3}14 & 3 & 0 & 0 & \cellcolor[HTML]{C5E0B3}11 & 3 & 0 & 0 & \cellcolor[HTML]{C5E0B3}14 \\
\midrule
\multicolumn{1}{l}{EDD} & \multicolumn{4}{c}{El (z9)} & \multicolumn{4}{c}{Er (z10)} & \multicolumn{4}{c}{Es (z11)} & \multicolumn{4}{c}{Sl (z12)} \\
& C & 1 & 2 & 3 & C & 1 & 2 & 3 & C & 1 & 2 & 3 & C & 1 & 2 & 3 \\
\midrule
 & 1 & \cellcolor[HTML]{C5E0B3}317 & 8 & 0 & 1 & \cellcolor[HTML]{C5E0B3}317 & 6 & 0 & 1 & \cellcolor[HTML]{C5E0B3}317 & 4 & 9 & 1 & \cellcolor[HTML]{C5E0B3}303 & 1 & 3 \\
 & 2 & 0 & \cellcolor[HTML]{C5E0B3}6 & 0 & 2 & 0 & \cellcolor[HTML]{C5E0B3}8 & 0 & 2 & 0 & \cellcolor[HTML]{C5E0B3}10 & 5 & 2 & 14 & \cellcolor[HTML]{C5E0B3}13 & 11 \\
 & 3 & 0 & 0 & \cellcolor[HTML]{C5E0B3}14 & 3 & 0 & 0 & \cellcolor[HTML]{C5E0B3}14 & 3 & 0 & 0 & \cellcolor[HTML]{C5E0B3}0 & 3 & 0 & 0 & \cellcolor[HTML]{C5E0B3}0 \\
\midrule
\multicolumn{1}{l}{} & \multicolumn{4}{c}{Sr (z13)} & \multicolumn{4}{c}{Ss (z14)} & \multicolumn{4}{c}{wl (z15)} & \multicolumn{4}{c}{ws (z16)} \\
& C & 1 & 2 & 3 & C & 1 & 2 & 3 & C & 1 & 2 & 3 & C & 1 & 2 & 3 \\
\midrule
 & 1 & \cellcolor[HTML]{C5E0B3}317 & 4 & 0 & 1 & \cellcolor[HTML]{C5E0B3}316 & 6 & 0 & 1 & \cellcolor[HTML]{C5E0B3}317 & 6 & 1 & 1 & \cellcolor[HTML]{C5E0B3}305 & 4 & 2 \\
 & 2 & 0 & \cellcolor[HTML]{C5E0B3}9 & 0 & 2 & 1 & \cellcolor[HTML]{C5E0B3}8 & 0 & 2 & 0 & \cellcolor[HTML]{C5E0B3}8 & 0 & 2 & 0 & \cellcolor[HTML]{C5E0B3}7 & 11 \\
 & 3 & 0 & 1 & \cellcolor[HTML]{C5E0B3}14 & 3 & 0 & 0 & \cellcolor[HTML]{C5E0B3}14 & 3 & 0 & 0 & \cellcolor[HTML]{C5E0B3}13 & 3 & 11 & 4 & \cellcolor[HTML]{C5E0B3}1 \\
\midrule
\multicolumn{1}{l}{} & \multicolumn{4}{c}{Nl (z17)} & \multicolumn{4}{c}{Nr (z18)} & \multicolumn{4}{c}{Ns (z19)} & \multicolumn{4}{c}{Average} \\
& C & 1 & 2 & 3 & C & 1 & 2 & 3 & C & 1 & 2 & 3 & C & 1 & 2 & 3 \\
\midrule
 & 1 & \cellcolor[HTML]{C5E0B3}317 & 1 & 0 & 1 & \cellcolor[HTML]{C5E0B3}315 & 6 & 0 & 1 & \cellcolor[HTML]{C5E0B3}317 & 5 & 0 & 1 & \cellcolor[HTML]{C5E0B3}314 & 5 & 1 \\
 & 2 & 0 & \cellcolor[HTML]{C5E0B3}13 & 0 & 2 & 1 & \cellcolor[HTML]{C5E0B3}9 & 0 & 2 & 0 & \cellcolor[HTML]{C5E0B3}9 & 1 & 2 & 2 & \cellcolor[HTML]{C5E0B3}9 & 3 \\
 & 3 & 0 & 0 & \cellcolor[HTML]{C5E0B3}14 & 3 & 0 & 0 & \cellcolor[HTML]{C5E0B3}14 & 3 & 0 & 0 & \cellcolor[HTML]{C5E0B3}13 & 3 & 1 & 0 & \cellcolor[HTML]{C5E0B3}10 \\
\midrule
\end{longtable}
\end{landscape}

\begin{landscape}
\begin{longtable}{l@{\hspace{0.4em}}*{4}{crrr}@{\hspace{0.4em}}}
\caption{Confusion matrices of ratio-based AIC in the PM sessions in 2D data.} \label{tab:a4} \\
\toprule
\endfirsthead
\caption[]{Confusion matrices of ratio-based AIC in the PM sessions in 2D data. (continued)} \\
\toprule
\endhead
\bottomrule
\endfoot
\multicolumn{1}{l}{Entry} & \multicolumn{4}{c}{E (z1)} & \multicolumn{4}{c}{S (z2)} & \multicolumn{4}{c}{W (z3)} & \multicolumn{4}{c}{N (z4)} \\
& C & 1 & 2 & 3 & C & 1 & 2 & 3 & C & 1 & 2 & 3 & C & 1 & 2 & 3 \\
\midrule
 & 1 & \cellcolor[HTML]{C5E0B3}276 & 10 & 0 & 1 & \cellcolor[HTML]{C5E0B3}273 & 5 & 0 & 1 & \cellcolor[HTML]{C5E0B3}287 & 14 & 0 & 1 & \cellcolor[HTML]{C5E0B3}259 & 16 & 0 \\
 & 2 & 13 & \cellcolor[HTML]{C5E0B3}18 & 0 & 2 & 11 & \cellcolor[HTML]{C5E0B3}19 & 0 & 2 & 1 & \cellcolor[HTML]{C5E0B3}13 & 0 & 2 & 30 & \cellcolor[HTML]{C5E0B3}12 & 6 \\
 & 3 & 0 & 0 & \cellcolor[HTML]{C5E0B3}28 & 3 & 0 & 9 & \cellcolor[HTML]{C5E0B3}28 & 3 & 0 & 2 & \cellcolor[HTML]{C5E0B3}28 & 3 & 0 & 0 & \cellcolor[HTML]{C5E0B3}22 \\
\midrule
\multicolumn{1}{l}{Exit} & \multicolumn{4}{c}{E (z5)} & \multicolumn{4}{c}{S (z6)} & \multicolumn{4}{c}{W (z7)} & \multicolumn{4}{c}{N (z8)} \\
& C & 1 & 2 & 3 & C & 1 & 2 & 3 & C & 1 & 2 & 3 & C & 1 & 2 & 3 \\
\midrule
 & 1 & \cellcolor[HTML]{C5E0B3}288 & 14 & 0 & 1 & \cellcolor[HTML]{C5E0B3}267 & 13 & 0 & 1 & \cellcolor[HTML]{C5E0B3}288 & 19 & 0 & 1 & \cellcolor[HTML]{C5E0B3}286 & 19 & 1 \\
 & 2 & 0 & \cellcolor[HTML]{C5E0B3}14 & 0 & 2 & 21 & \cellcolor[HTML]{C5E0B3}16 & 10 & 2 & 0 & \cellcolor[HTML]{C5E0B3}10 & 0 & 2 & 0 & \cellcolor[HTML]{C5E0B3}11 & 0 \\
 & 3 & 0 & 1 & \cellcolor[HTML]{C5E0B3}28 & 3 & 0 & 0 & \cellcolor[HTML]{C5E0B3}18 & 3 & 0 & 0 & \cellcolor[HTML]{C5E0B3}28 & 3 & 0 & 1 & \cellcolor[HTML]{C5E0B3}27 \\
\midrule
\multicolumn{1}{l}{EDD} & \multicolumn{4}{c}{El (z9)} & \multicolumn{4}{c}{Er (z10)} & \multicolumn{4}{c}{Es (z11)} & \multicolumn{4}{c}{Sl (z12)} \\
& C & 1 & 2 & 3 & C & 1 & 2 & 3 & C & 1 & 2 & 3 & C & 1 & 2 & 3 \\
\midrule
 & 1 & \cellcolor[HTML]{C5E0B3}289 & 16 & 1 & 1 & \cellcolor[HTML]{C5E0B3}267 & 16 & 0 & 1 & \cellcolor[HTML]{C5E0B3}289 & 10 & 0 & 1 & \cellcolor[HTML]{C5E0B3}288 & 20 & 3 \\
 & 2 & 0 & \cellcolor[HTML]{C5E0B3}12 & 0 & 2 & 22 & \cellcolor[HTML]{C5E0B3}12 & 2 & 2 & 0 & \cellcolor[HTML]{C5E0B3}18 & 0 & 2 & 0 & \cellcolor[HTML]{C5E0B3}9 & 0 \\
 & 3 & 0 & 0 & \cellcolor[HTML]{C5E0B3}27 & 3 & 0 & 0 & \cellcolor[HTML]{C5E0B3}26 & 3 & 0 & 0 & \cellcolor[HTML]{C5E0B3}28 & 3 & 0 & 0 & \cellcolor[HTML]{C5E0B3}25 \\
\midrule
\multicolumn{1}{l}{} & \multicolumn{4}{c}{Sr (z13)} & \multicolumn{4}{c}{Ss (z14)} & \multicolumn{4}{c}{wl (z15)} & \multicolumn{4}{c}{ws (z16)} \\
& C & 1 & 2 & 3 & C & 1 & 2 & 3 & C & 1 & 2 & 3 & C & 1 & 2 & 3 \\
\midrule
 & 1 & \cellcolor[HTML]{C5E0B3}288 & 13 & 25 & 1 & \cellcolor[HTML]{C5E0B3}285 & 15 & 0 & 1 & \cellcolor[HTML]{C5E0B3}289 & 17 & 19 & 1 & \cellcolor[HTML]{C5E0B3}288 & 13 & 10 \\
 & 2 & 0 & \cellcolor[HTML]{C5E0B3}16 & 3 & 2 & 0 & \cellcolor[HTML]{C5E0B3}16 & 0 & 2 & 0 & \cellcolor[HTML]{C5E0B3}11 & 9 & 2 & 0 & \cellcolor[HTML]{C5E0B3}16 & 7 \\
 & 3 & 0 & 0 & \cellcolor[HTML]{C5E0B3}0 & 3 & 0 & 1 & \cellcolor[HTML]{C5E0B3}28 & 3 & 0 & 0 & \cellcolor[HTML]{C5E0B3}0 & 3 & 0 & 0 & \cellcolor[HTML]{C5E0B3}11 \\
\midrule
\multicolumn{1}{l}{} & \multicolumn{4}{c}{Nl (z17)} & \multicolumn{4}{c}{Nr (z18)} & \multicolumn{4}{c}{Ns (z19)} & \multicolumn{4}{c}{Average} \\
& C & 1 & 2 & 3 & C & 1 & 2 & 3 & C & 1 & 2 & 3 & C & 1 & 2 & 3 \\
\midrule
 & 1 & \cellcolor[HTML]{C5E0B3}289 & 18 & 0 & 1 & \cellcolor[HTML]{C5E0B3}278 & 11 & 0 & 1 & \cellcolor[HTML]{C5E0B3}289 & 14 & 0 & 1 & \cellcolor[HTML]{C5E0B3}282 & 14 & 3 \\
 & 2 & 0 & \cellcolor[HTML]{C5E0B3}10 & 0 & 2 & 11 & \cellcolor[HTML]{C5E0B3}17 & 0 & 2 & 0 & \cellcolor[HTML]{C5E0B3}14 & 0 & 2 & 6 & \cellcolor[HTML]{C5E0B3}14 & 2 \\
 & 3 & 0 & 0 & \cellcolor[HTML]{C5E0B3}28 & 3 & 0 & 0 & \cellcolor[HTML]{C5E0B3}28 & 3 & 0 & 0 & \cellcolor[HTML]{C5E0B3}28 & 3 & 0 & 1 & \cellcolor[HTML]{C5E0B3}23 \\
\midrule
\end{longtable}
\end{landscape}

\begin{landscape}
\begin{longtable}{l@{\hspace{0.4em}}*{4}{crrr}@{\hspace{0.4em}}}
\caption{Confusion matrices of ratio-based AIC in the AM sessions in 3D data.} \label{tab:a5} \\
\toprule
\endfirsthead
\caption[]{Confusion matrices of ratio-based AIC in the AM sessions in 3D data. (continued)} \\
\toprule
\endhead
\bottomrule
\endfoot
\multicolumn{1}{l}{Entry} & \multicolumn{4}{c}{E (z1)} & \multicolumn{4}{c}{S (z2)} & \multicolumn{4}{c}{W (z3)} & \multicolumn{4}{c}{N (z4)} \\
& C & 1 & 2 & 3 & C & 1 & 2 & 3 & C & 1 & 2 & 3 & C & 1 & 2 & 3 \\
\midrule
 & 1 & \cellcolor[HTML]{C5E0B3}317 & 3 & 0 & 1 & \cellcolor[HTML]{C5E0B3}316 & 8 & 0 & 1 & \cellcolor[HTML]{C5E0B3}316 & 0 & 0 & 1 & \cellcolor[HTML]{C5E0B3}301 & 3 & 0 \\
 & 2 & 0 & \cellcolor[HTML]{C5E0B3}11 & 0 & 2 & 0 & \cellcolor[HTML]{C5E0B3}7 & 0 & 2 & 0 & \cellcolor[HTML]{C5E0B3}15 & 0 & 2 & 15 & \cellcolor[HTML]{C5E0B3}12 & 14 \\
 & 3 & 0 & 0 & \cellcolor[HTML]{C5E0B3}14 & 3 & 0 & 0 & \cellcolor[HTML]{C5E0B3}14 & 3 & 0 & 0 & \cellcolor[HTML]{C5E0B3}14 & 3 & 0 & 0 & \cellcolor[HTML]{C5E0B3}0 \\
\midrule
\multicolumn{1}{l}{Exit} & \multicolumn{4}{c}{E (z5)} & \multicolumn{4}{c}{S (z6)} & \multicolumn{4}{c}{W (z7)} & \multicolumn{4}{c}{N (z8)} \\
& C & 1 & 2 & 3 & C & 1 & 2 & 3 & C & 1 & 2 & 3 & C & 1 & 2 & 3 \\
\midrule
 & 1 & \cellcolor[HTML]{C5E0B3}314 & 2 & 0 & 1 & \cellcolor[HTML]{C5E0B3}317 & 4 & 0 & 1 & \cellcolor[HTML]{C5E0B3}316 & 6 & 0 & 1 & \cellcolor[HTML]{C5E0B3}317 & 4 & 0 \\
 & 2 & 3 & \cellcolor[HTML]{C5E0B3}12 & 0 & 2 & 0 & \cellcolor[HTML]{C5E0B3}10 & 0 & 2 & 0 & \cellcolor[HTML]{C5E0B3}9 & 2 & 2 & 0 & \cellcolor[HTML]{C5E0B3}10 & 0 \\
 & 3 & 0 & 0 & \cellcolor[HTML]{C5E0B3}14 & 3 & 0 & 0 & \cellcolor[HTML]{C5E0B3}14 & 3 & 0 & 0 & \cellcolor[HTML]{C5E0B3}12 & 3 & 0 & 0 & \cellcolor[HTML]{C5E0B3}14 \\
\midrule
\multicolumn{1}{l}{EDD} & \multicolumn{4}{c}{El (z9)} & \multicolumn{4}{c}{Er (z10)} & \multicolumn{4}{c}{Es (z11)} & \multicolumn{4}{c}{Sl (z12)} \\
& C & 1 & 2 & 3 & C & 1 & 2 & 3 & C & 1 & 2 & 3 & C & 1 & 2 & 3 \\
\midrule
 & 1 & \cellcolor[HTML]{C5E0B3}317 & 7 & 0 & 1 & \cellcolor[HTML]{C5E0B3}317 & 3 & 0 & 1 & \cellcolor[HTML]{C5E0B3}317 & 10 & 4 & 1 & \cellcolor[HTML]{C5E0B3}317 & 5 & 0 \\
 & 2 & 0 & \cellcolor[HTML]{C5E0B3}7 & 0 & 2 & 0 & \cellcolor[HTML]{C5E0B3}11 & 0 & 2 & 0 & \cellcolor[HTML]{C5E0B3}4 & 0 & 2 & 0 & \cellcolor[HTML]{C5E0B3}9 & 0 \\
 & 3 & 0 & 0 & \cellcolor[HTML]{C5E0B3}14 & 3 & 0 & 0 & \cellcolor[HTML]{C5E0B3}14 & 3 & 0 & 0 & \cellcolor[HTML]{C5E0B3}10 & 3 & 0 & 0 & \cellcolor[HTML]{C5E0B3}14 \\
\midrule
\multicolumn{1}{l}{} & \multicolumn{4}{c}{Sr (z13)} & \multicolumn{4}{c}{Ss (z14)} & \multicolumn{4}{c}{wl (z15)} & \multicolumn{4}{c}{ws (z16)} \\
& C & 1 & 2 & 3 & C & 1 & 2 & 3 & C & 1 & 2 & 3 & C & 1 & 2 & 3 \\
\midrule
 & 1 & \cellcolor[HTML]{C5E0B3}317 & 0 & 0 & 1 & \cellcolor[HTML]{C5E0B3}317 & 5 & 0 & 1 & \cellcolor[HTML]{C5E0B3}317 & 7 & 14 & 1 & \cellcolor[HTML]{C5E0B3}315 & 6 & 0 \\
 & 2 & 0 & \cellcolor[HTML]{C5E0B3}14 & 0 & 2 & 0 & \cellcolor[HTML]{C5E0B3}9 & 0 & 2 & 0 & \cellcolor[HTML]{C5E0B3}7 & 0 & 2 & 1 & \cellcolor[HTML]{C5E0B3}9 & 1 \\
 & 3 & 0 & 0 & \cellcolor[HTML]{C5E0B3}14 & 3 & 0 & 0 & \cellcolor[HTML]{C5E0B3}14 & 3 & 0 & 0 & \cellcolor[HTML]{C5E0B3}0 & 3 & 0 & 0 & \cellcolor[HTML]{C5E0B3}13 \\
\midrule
\multicolumn{1}{l}{} & \multicolumn{4}{c}{Nl (z17)} & \multicolumn{4}{c}{Nr (z18)} & \multicolumn{4}{c}{Ns (z19)} & \multicolumn{4}{c}{Average} \\
& C & 1 & 2 & 3 & C & 1 & 2 & 3 & C & 1 & 2 & 3 & C & 1 & 2 & 3 \\
\midrule
 & 1 & \cellcolor[HTML]{C5E0B3}317 & 6 & 0 & 1 & \cellcolor[HTML]{C5E0B3}316 & 1 & 0 & 1 & \cellcolor[HTML]{C5E0B3}317 & 3 & 0 & 1 & \cellcolor[HTML]{C5E0B3}316 & 4 & 1 \\
 & 2 & 0 & \cellcolor[HTML]{C5E0B3}8 & 0 & 2 & 0 & \cellcolor[HTML]{C5E0B3}14 & 0 & 2 & 0 & \cellcolor[HTML]{C5E0B3}11 & 0 & 2 & 1 & \cellcolor[HTML]{C5E0B3}10 & 1 \\
 & 3 & 0 & 0 & \cellcolor[HTML]{C5E0B3}14 & 3 & 0 & 0 & \cellcolor[HTML]{C5E0B3}14 & 3 & 0 & 0 & \cellcolor[HTML]{C5E0B3}14 & 3 & 0 & 0 & \cellcolor[HTML]{C5E0B3}12 \\
\midrule
\end{longtable}
\end{landscape}

\begin{landscape}
\begin{longtable}{l@{\hspace{0.4em}}*{4}{crrr}@{\hspace{0.4em}}}
\caption{Confusion matrices of ratio-based AIC in the PM sessions in 3D data.} \label{tab:a6} \\
\toprule
\endfirsthead
\caption[]{Confusion matrices of ratio-based AIC in the PM sessions in 3D data. (continued)} \\
\toprule
\endhead
\bottomrule
\endfoot
\multicolumn{1}{l}{Entry} & \multicolumn{4}{c}{E (z1)} & \multicolumn{4}{c}{S (z2)} & \multicolumn{4}{c}{W (z3)} & \multicolumn{4}{c}{N (z4)} \\
& C & 1 & 2 & 3 & C & 1 & 2 & 3 & C & 1 & 2 & 3 & C & 1 & 2 & 3 \\
\midrule
 & 1 & \cellcolor[HTML]{C5E0B3}287 & 9 & 0 & 1 & \cellcolor[HTML]{C5E0B3}284 & 3 & 0 & 1 & \cellcolor[HTML]{C5E0B3}288 & 12 & 0 & 1 & \cellcolor[HTML]{C5E0B3}256 & 11 & 0 \\
 & 2 & 2 & \cellcolor[HTML]{C5E0B3}19 & 0 & 2 & 0 & \cellcolor[HTML]{C5E0B3}26 & 2 & 2 & 0 & \cellcolor[HTML]{C5E0B3}15 & 0 & 2 & 33 & \cellcolor[HTML]{C5E0B3}17 & 28 \\
 & 3 & 0 & 0 & \cellcolor[HTML]{C5E0B3}28 & 3 & 0 & 4 & \cellcolor[HTML]{C5E0B3}26 & 3 & 0 & 2 & \cellcolor[HTML]{C5E0B3}28 & 3 & 0 & 0 & \cellcolor[HTML]{C5E0B3}0 \\
\midrule
\multicolumn{1}{l}{Exit} & \multicolumn{4}{c}{E (z5)} & \multicolumn{4}{c}{S (z6)} & \multicolumn{4}{c}{W (z7)} & \multicolumn{4}{c}{N (z8)} \\
& C & 1 & 2 & 3 & C & 1 & 2 & 3 & C & 1 & 2 & 3 & C & 1 & 2 & 3 \\
\midrule
 & 1 & \cellcolor[HTML]{C5E0B3}288 & 8 & 0 & 1 & \cellcolor[HTML]{C5E0B3}285 & 8 & 0 & 1 & \cellcolor[HTML]{C5E0B3}288 & 14 & 0 & 1 & \cellcolor[HTML]{C5E0B3}277 & 2 & 2 \\
 & 2 & 0 & \cellcolor[HTML]{C5E0B3}21 & 0 & 2 & 3 & \cellcolor[HTML]{C5E0B3}20 & 2 & 2 & 0 & \cellcolor[HTML]{C5E0B3}15 & 0 & 2 & 9 & \cellcolor[HTML]{C5E0B3}29 & 0 \\
 & 3 & 0 & 0 & \cellcolor[HTML]{C5E0B3}28 & 3 & 0 & 1 & \cellcolor[HTML]{C5E0B3}26 & 3 & 0 & 0 & \cellcolor[HTML]{C5E0B3}28 & 3 & 0 & 0 & \cellcolor[HTML]{C5E0B3}26 \\
\midrule
\multicolumn{1}{l}{EDD} & \multicolumn{4}{c}{El (z9)} & \multicolumn{4}{c}{Er (z10)} & \multicolumn{4}{c}{Es (z11)} & \multicolumn{4}{c}{Sl (z12)} \\
& C & 1 & 2 & 3 & C & 1 & 2 & 3 & C & 1 & 2 & 3 & C & 1 & 2 & 3 \\
\midrule
 & 1 & \cellcolor[HTML]{C5E0B3}289 & 15 & 0 & 1 & \cellcolor[HTML]{C5E0B3}286 & 7 & 0 & 1 & \cellcolor[HTML]{C5E0B3}289 & 9 & 0 & 1 & \cellcolor[HTML]{C5E0B3}288 & 13 & 0 \\
 & 2 & 0 & \cellcolor[HTML]{C5E0B3}13 & 0 & 2 & 3 & \cellcolor[HTML]{C5E0B3}21 & 0 & 2 & 0 & \cellcolor[HTML]{C5E0B3}19 & 0 & 2 & 0 & \cellcolor[HTML]{C5E0B3}16 & 0 \\
 & 3 & 0 & 0 & \cellcolor[HTML]{C5E0B3}28 & 3 & 0 & 0 & \cellcolor[HTML]{C5E0B3}28 & 3 & 0 & 0 & \cellcolor[HTML]{C5E0B3}28 & 3 & 0 & 0 & \cellcolor[HTML]{C5E0B3}28 \\
\midrule
\multicolumn{1}{l}{} & \multicolumn{4}{c}{Sr (z13)} & \multicolumn{4}{c}{Ss (z14)} & \multicolumn{4}{c}{wl (z15)} & \multicolumn{4}{c}{ws (z16)} \\
& C & 1 & 2 & 3 & C & 1 & 2 & 3 & C & 1 & 2 & 3 & C & 1 & 2 & 3 \\
\midrule
 & 1 & \cellcolor[HTML]{C5E0B3}288 & 13 & 27 & 1 & \cellcolor[HTML]{C5E0B3}285 & 7 & 0 & 1 & \cellcolor[HTML]{C5E0B3}289 & 14 & 26 & 1 & \cellcolor[HTML]{C5E0B3}288 & 10 & 4 \\
 & 2 & 0 & \cellcolor[HTML]{C5E0B3}15 & 1 & 2 & 0 & \cellcolor[HTML]{C5E0B3}25 & 0 & 2 & 0 & \cellcolor[HTML]{C5E0B3}14 & 2 & 2 & 0 & \cellcolor[HTML]{C5E0B3}19 & 2 \\
 & 3 & 0 & 1 & \cellcolor[HTML]{C5E0B3}0 & 3 & 0 & 0 & \cellcolor[HTML]{C5E0B3}28 & 3 & 0 & 0 & \cellcolor[HTML]{C5E0B3}0 & 3 & 0 & 0 & \cellcolor[HTML]{C5E0B3}22 \\
\midrule
\multicolumn{1}{l}{} & \multicolumn{4}{c}{Nl (z17)} & \multicolumn{4}{c}{Nr (z18)} & \multicolumn{4}{c}{Ns (z19)} & \multicolumn{4}{c}{Average} \\
& C & 1 & 2 & 3 & C & 1 & 2 & 3 & C & 1 & 2 & 3 & C & 1 & 2 & 3 \\
\midrule
 & 1 & \cellcolor[HTML]{C5E0B3}289 & 13 & 0 & 1 & \cellcolor[HTML]{C5E0B3}289 & 7 & 0 & 1 & \cellcolor[HTML]{C5E0B3}289 & 13 & 0 & 1 & \cellcolor[HTML]{C5E0B3}285 & 10 & 3 \\
 & 2 & 0 & \cellcolor[HTML]{C5E0B3}15 & 0 & 2 & 0 & \cellcolor[HTML]{C5E0B3}21 & 0 & 2 & 0 & \cellcolor[HTML]{C5E0B3}15 & 0 & 2 & 3 & \cellcolor[HTML]{C5E0B3}19 & 2 \\
 & 3 & 0 & 0 & \cellcolor[HTML]{C5E0B3}28 & 3 & 0 & 0 & \cellcolor[HTML]{C5E0B3}28 & 3 & 0 & 0 & \cellcolor[HTML]{C5E0B3}28 & 3 & 0 & 0 & \cellcolor[HTML]{C5E0B3}23 \\
\midrule
\end{longtable}
\end{landscape}

\bibliographystyle{unsrt}
\bibliography{references}

\section*{Author Biographies}

\noindent\begin{minipage}[t]{0.18\textwidth}
\includegraphics[width=\textwidth]{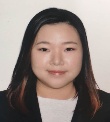}
\end{minipage}\hfill
\begin{minipage}[t]{0.78\textwidth}
\textbf{Carol H.\,M. Wong} received the B.Sc.\ degree in mathematical science from Hong Kong Baptist University, China in 2016. Her research interests include outlier detection, traffic flow analysis, pattern recognition and data mining.
\end{minipage}

\vspace{1em}
\noindent\begin{minipage}[t]{0.18\textwidth}
\includegraphics[width=\textwidth]{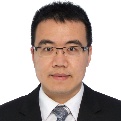}
\end{minipage}\hfill
\begin{minipage}[t]{0.78\textwidth}
\textbf{Henry Y.\,T. Ngan} (S'02-M'08-SM'13) received the M.Phil.\ and Ph.D.\ degrees in electrical and electronic engineering at The University of Hong Kong (HKU), China. He is currently the Director of Wisepine Forest, Hong Kong. He was a Research Assistant Professor in mathematics, Hong Kong Baptist University in 2013--2018. He is a senior member of IEEE.
\end{minipage}

\vspace{1em}
\noindent\begin{minipage}[t]{0.18\textwidth}
\includegraphics[width=\textwidth]{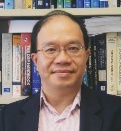}
\end{minipage}\hfill
\begin{minipage}[t]{0.78\textwidth}
\textbf{Nelson H.\,C. Yung} (M'85-SM'96) received his B.Sc.\ and Ph.D.\ degrees from Newcastle University, UK. He joined the University of Hong Kong in 1993 as Associate Professor, until 2015. He currently works as Principal Expert at Yung \& Partners Limited. He is a Chartered Electrical Engineer, member of the HKIE, IET and senior member of the IEEE.
\end{minipage}

\vspace{1em}
\noindent\begin{minipage}[t]{0.18\textwidth}
\includegraphics[width=\textwidth]{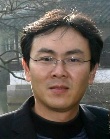}
\end{minipage}\hfill
\begin{minipage}[t]{0.78\textwidth}
\textbf{Alan Wee-Chung Liew} (M'02-SM'05) is currently a Professor and Head of the School of Information \& Communication Technology, Griffith University, Australia. His research interest includes medical imaging, bioinformatics, computer vision, pattern recognition, and machine learning. He is on the editorial board of several journals, including the IEEE Transactions on Fuzzy Systems. He is a Fellow of the Queensland Academy of Arts and Sciences, a Fellow of the Australian Computer Society and a senior member of the IEEE.
\end{minipage}

\end{document}